\documentclass[letterpaper,11pt]{article}
\usepackage[letterpaper,textwidth=6.5in,textheight=9in,centering,footskip=26pt]{geometry}
\usepackage[T1]{fontenc}
\usepackage{times}

\usepackage{amsmath,amssymb,amsthm,mathtools}
\usepackage{microtype}
\usepackage{tikz}
\usepackage{booktabs}
\usepackage{algorithm,algorithmic}
\usepackage[font=small,labelfont=it,labelsep=period,skip=6pt]{caption}
\usepackage[round,authoryear]{natbib}

\usepackage[hyperfootnotes=false,hidelinks,bookmarksnumbered,pdfencoding=auto]{hyperref}
\input{glyphtounicode}
\newcommand{\PaperTitle}{When Is Online Policy Learning Sample-Efficient? A Minimax Characterization and Sharp Thresholds for Spanning Capacity}
\newcommand{\AllAuthors}{Zhengbin Chen, Gaoyuan Li, Yunsen Liang, Hongqi Shan, Xinyu Wang, Jiayi Xin}
\hypersetup{pdftitle={\PaperTitle},pdfauthor={\AllAuthors},
  pdfsubject={Minimax sample complexity and spanning capacity in online policy learning},
  pdfkeywords={spanning capacity, policy learning, online reinforcement learning, sample complexity}}

\DeclareMathSizes{10.5}{10}{7}{5}

\setcitestyle{authoryear,round,citesep={;},aysep={,},yysep={,}}
\makeatletter
\renewcommand{\@seccntformat}[1]{\csname the#1\endcsname.\enspace}
\renewcommand{\section}{\@startsection{section}{1}{\z@}{-11pt plus -3pt minus -1pt}{3pt}{\large\bfseries\raggedright}}
\renewcommand{\subsection}{\@startsection{subsection}{2}{\z@}{-8pt plus -2pt minus -1pt}{1pt}{\normalsize\bfseries\raggedright}}
\renewcommand{\paragraph}{\@startsection{paragraph}{4}{\z@}{7pt plus 2pt minus 1pt}{-.6em}{\normalsize\bfseries}}
\renewcommand{\footnoterule}{\kern-3pt\hrule width .9in\kern 2.6pt}
\makeatother
\newtheoremstyle{result}{5pt}{5pt}{\itshape}{}{\bfseries}{.}{.45em}{}

\theoremstyle{result}
\newtheorem{theorem}{Theorem}[section]
\newtheorem{proposition}[theorem]{Proposition}
\newtheorem{lemma}[theorem]{Lemma}

\theoremstyle{definition}
\newtheorem{definition}[theorem]{Definition}
\newcommand{\eps}{\varepsilon}
\newcommand{\E}{\mathbb{E}}
\newcommand{\Prob}{\mathbb{P}}
\newcommand{\ind}{\mathbf{1}}
\newcommand{\X}{\mathcal{X}}
\newcommand{\A}{\mathcal{A}}
\newcommand{\B}{\mathcal{B}}
\newcommand{\I}{\mathcal{I}}
\newcommand{\SC}{\textnormal{\textsc{Segment~Cover}}}

\newcommand{\poly}{\operatorname{poly}}
\newcommand{\KL}{\operatorname{KL}}
\newcommand{\kl}{\operatorname{kl}}
\newcommand{\piout}{\widehat{\pi}}
\newcommand{\reg}{\mathcal{J}}
\newcommand{\affmark}[1]{\textsuperscript{\normalfont #1}}
\newcommand{\auth}[2]{\mbox{\textbf{#1}\,\affmark{#2}}}
\newcommand{\email}[1]{\href{mailto:#1}{\texttt{#1}}}

\begin{document}
\linespread{0.97}\selectfont
\setlength{\abovedisplayskip}{7pt plus 2pt minus 3pt}
\setlength{\belowdisplayskip}{7pt plus 2pt minus 3pt}
\setlength{\abovedisplayshortskip}{3pt plus 1pt}
\setlength{\belowdisplayshortskip}{5pt plus 1pt minus 2pt}
\begingroup
\centering
\setlength{\parskip}{0pt}
\hrule height 1pt
\vskip 13pt
{\fontsize{15}{18}\selectfont\bfseries
When Is Online Policy Learning Sample-Efficient?\\
{\fontsize{14.25}{18}\selectfont A Minimax Characterization and Sharp Thresholds for Spanning Capacity}\par}
\vskip 12pt
\hrule height 1pt
\vskip 15pt
\hbox to \linewidth{%
\auth{Zhengbin Chen}{*}\hfill
\auth{Gaoyuan Li}{\textdagger}\hfill
\auth{Yunsen Liang}{\textdaggerdbl}\hfill
\auth{Hongqi Shan}{\textdagger}\hfill
\auth{Xinyu Wang}{\textsection}\hfill
\auth{Jiayi Xin}{\textparagraph}}\par
\endgroup
\begingroup
\renewcommand{\thefootnote}{}
\footnotetext{\hspace*{-1.8em}\begin{minipage}[t]{\textwidth}
\footnotesize\setlength{\parskip}{1.4pt}
\affmark{*}\,Shanghai University of Finance and Economics\hfill\email{zbchen2005@gmail.com}\par
\affmark{\textdagger}\,Renmin University of China\hfill
\email{logey04@ruc.edu.cn},\enspace\email{shanhongqi77@ruc.edu.cn}\par
\affmark{\textdaggerdbl}\,Gaoling School of Artificial Intelligence, Renmin University of China\hfill\email{miraclysyunsenl@gmail.com}\par
\affmark{\textsection}\,Shenzhen International Graduate School, Tsinghua University\hfill\email{xy-w26@mails.tsinghua.edu.cn}\par
\affmark{\textparagraph}\,National University of Singapore\hfill\email{xinjiayi@u.nus.edu}\par
\end{minipage}}
\endgroup
\vskip 9pt
{\centering\large\bfseries Abstract\par}
\begingroup

\leftskip=1.6em\rightskip=1.6em
We identify a sharp threshold for sample-efficient online policy learning in terms of spanning capacity. Consider binary actions, horizon $H$, and classes of at most $2^H$ policies with spanning capacity at most $B$. At fixed accuracy and confidence, the minimax cost of competing with the best policy in the class is polynomial in $H$ if and only if $B$ is at most polylogarithmic in $H$. At $B=H$, the rate is $H^{\Theta(\log H/\log\log H)}$ episodes, even with one random transition and a value gap of one.

We prove matching bounds on the logarithm of the minimax episode count as the horizon, class size, capacity, accuracy, and confidence vary. For classes of at most $N\le H$ policies, raising $B$ from two to three increases the cost at fixed accuracy and confidence from $\Theta(\log N)$ to $\Theta(N)$. At $B=H$, the linear dependence extends to quasipolynomially many candidates.

Our algorithm, Segment Cover, learns where to split trajectories to share data across policies. Its sample complexity is polynomial in the spanning capacity and the maximum number of states per layer where two distinct policies both deviate from a reference policy. With overlap one, we construct efficiently learnable classes whose minimum sunflower size attains its maximum of $2^H$.\par
\endgroup

\section{Introduction}\label{sec:intro}

In a contextual bandit, one reward informs every policy that prescribes the chosen action in the observed context \citep{agarwal}. With binary actions, competing with the best of $N$ policies costs $\Theta(\log N)$ samples in the worst case at fixed accuracy and confidence. In a sequential problem, an action also determines which rewards remain observable. If the $N$ policies prescribe different stopping times, each episode tests just one time. Finding a near-optimal time can take $\Theta(N)$ episodes.

The cost of policy search depends on how the learner can collect data. With a simulator, one can compare policies on a shared trajectory tree \citep{kearns} or with common random seeds \citep{pegasus}. Even with resets, a deterministic learner required to return a class member may need exponentially many samples \citep{kls}. Using only complete episodes, \citet{dann} achieve logarithmic dependence on class size under low-rank dynamics. We study what the policy class alone guarantees under arbitrary dynamics.

\citet{jia} introduced \emph{spanning capacity}, the largest number of state--action pairs a class can visit in one layer under common deterministic dynamics. A binary contextual bandit uses at most two pairs. In the stopping problem, the actions of stopping and continuing account for two pairs. Policies that stopped earlier can occupy a third.

We prove that this extra pair can raise the minimax cost from logarithmic to linear in the class size. For up to $2^H$ binary policies, the threshold for polynomial sample complexity at fixed accuracy and confidence is polylogarithmic in the horizon $H$.

\subsection{Our Results}\label{sec:results}

The learner knows a finite class of deterministic policies. It observes complete episodes of $H$ steps and can use the full history to choose actions. Each policy's value is its expected total reward, with returns in $[0,1]$. The goal is to return a candidate within $\eps$ of the best value in the class with probability at least $1-\delta$.

For binary actions, let $T_B$ be the minimax number of episodes over classes of at most $N$ policies with spanning capacity at most $B$. This is the smallest budget sufficient for every such class and environment. Our minimax results hold for $0<\eps\le1/4$, $0<\delta\le1/3$, $N\ge2$ and $1\le B\le2^H$.

\begin{theorem}[Threshold for polynomial sample complexity]\label{thm:fixed}
Fix $\eps$ and $\delta$ and take $N=2^H$. Then $T_B$ is polynomial in $H$ if and only if $B$ is at most polylogarithmic in $H$. For $B=H$,
\begin{equation}\label{eq:threshold}
                  T_H=H^{\Theta(\log H/\log\log H)}.
\end{equation}
The lower bound holds with a single random transition and a known terminal reward. One candidate always earns one and all others always earn zero.
\end{theorem}

A simulator can sample any state--action pair on demand. At fixed accuracy and confidence, the bound of \citet[Theorem~1]{jia} gives $O(HB\log N)$ simulator queries. Substituting $B=H$ and $N=2^H$ yields $O(H^3)$ queries. Theorem~\ref{thm:fixed} shows that online, even with a unit value gap, locating the best policy takes quasipolynomially many episodes in the worst case.

Testing policies as separate arms by median elimination costs $O(N\eps^{-2}\log(1/\delta))$ episodes \citep{even}. Even a constant capacity can make this strategy optimal. All logs are base two except $\ln$.

\begin{theorem}[Exact rates]\label{thm:small}
For every horizon,
\begin{equation}\label{eq:stop}
 T_B=
 \begin{cases}
  0 & B=1,\\
  \Theta\!\left(\eps^{-2}\log(N/\delta)\right) & B=2,\\
  \Theta\!\left(N\eps^{-2}\log(1/\delta)\right) &
                 B\ge3\ \text{and}\ N\le B(1+H-\log B).
 \end{cases}
\end{equation}
\end{theorem}

At capacity one, all candidates agree. At capacity two, the learner can estimate all value differences from the same data at any horizon. With three state--action pairs per layer, the class can encode $N$ distinct stopping times when $N\le H$. The learner can test only one of them per episode (Section~\ref{sec:small}).

For example, fix $\eps,\delta$ and increase the class size limit from $N$ to $N^2\le H$. At capacity two the minimax cost stays of order $\log N$. At capacity three it rises from order $N$ to order $N^2$. At capacity $H$, the linear dependence on class size persists up to $H^{c\log H/\log\log H}$ candidates for a constant $c>0$.

\begin{theorem}[General minimax rate]\label{thm:lower}
For $B\ge3$ and sufficiently large $H$, uniformly in $N,B,\eps,\delta$,
\begin{equation}\label{eq:minimax}
 \log(1+T_B)=\Theta\!\left(
     \log\!\left(\frac{\log(N/\delta)}{\eps^2}\right)
     +\min\!\left\{\log N,\ H,\ \log\!\left(\frac{HB}{\eps}\right)\!\left(1+\frac{\log B}{\log\log(HB/\eps)}\right)\right\}
 \right).
\end{equation}
For $B\ge\sqrt H$ the lower bound holds with a fixed start, one random transition and a known terminal reward.
\end{theorem}

The first term in \eqref{eq:minimax} is the log cost of estimating $N$ policy values from shared samples. The minimum compares three ways to explore. The learner can test individual policies, sample the $2^H$ action strings uniformly, or reuse segments of trajectories across policies. Only the third strategy exploits the capacity bound.

Once $\log N$ exceeds the smaller of the other two terms in the minimum, $N$ enters \eqref{eq:minimax} only through $\log\log(N/\delta)$. Thus the episode count can grow at most polynomially in $\log N$ when the other parameters are fixed. The lower bounds hold even if learners may return arbitrary randomized, history-dependent policies.

\begin{table}[!ht]
\caption{Minimax episodes at fixed accuracy and confidence. The first two rows fix $N=H$ and vary only $B$. In the remaining rows $N=2^H$ and $a>0$ is any fixed constant.}
\label{tab:examples}
\centering
\begin{tabular*}{0.9\linewidth}{@{\extracolsep{\fill}}lll@{}}
\toprule
Capacity bound $B$ & Class size bound $N$ & Episodes $T_B$\\
\midrule
$2$ & $H$ & $\Theta(\log H)$\\
$3$ & $H$ & $\Theta(H)$\\
\midrule
$\lfloor(\log H)^a\rfloor$ & $2^H$ & $H^{\Theta(1)}$\\
$H$ & $2^H$ & $H^{\Theta(\log H/\log\log H)}$\\
$2^{\lfloor\sqrt{H\log H}\rfloor}$ & $2^H$ & $2^{\Theta(H)}$\\
\bottomrule
\end{tabular*}
\end{table}

The last three rows of Table~\ref{tab:examples} hold the class size limit at $2^H$. Changing only the capacity bound takes the optimal cost from polynomial to quasipolynomial to exponential. In the last row this happens even though the capacity bound itself is subexponential.

Our algorithm, \SC{}, exploits the fact that two policies can meet again after taking different actions. From that state they can share observations as long as their actions agree. \SC{} learns where to split trajectories from the data. Its guarantees hold for any finite action set and $0<\eps,\delta<1$.

\begin{theorem}[Segment Cover]\label{thm:quasi}
If both $B$ and $1/\eps$ are polynomially bounded in $H$, then \SC{} uses at most
\[
               H^{O(\log H/\log\log H)}\log(2N/\delta)
               \quad\text{episodes}.
\]
It runs one candidate per episode and returns a candidate within $\eps$ of the best with probability at least $1-\delta$.
\end{theorem}

The cost is logarithmic in the class size and independent of the state count. At fixed $\eps,\delta$ with $B=H$ and $N=2^H$, this matches the exponent in \eqref{eq:threshold} up to constant factors. Theorem~\ref{thm:upper} gives the full bound.

A simple condition on policy actions can reduce the cost to a polynomial. Fix a reference policy and call a state a \emph{deviation} for a candidate if the two prescribe different actions there.

\begin{theorem}[Pairwise overlap of deviations]\label{thm:overlap}
Suppose that in each layer, any two distinct candidates share at most $d$ deviations from the same reference policy. Then \SC{} with the parameters in Appendix~\ref{app:overlap} achieves the same accuracy and confidence in
\begin{equation}\label{eq:overlapbudget}
 \operatorname{poly}(H,B,d+1,1/\eps)\log(2N/\delta)
 \quad\text{episodes}.
\end{equation}
\end{theorem}

The overlap condition permits a policy to deviate at arbitrarily many states. It restricts only how often two policies deviate together. This distinction allows efficient learning even when every \emph{sunflower} is large. A sunflower covers each candidate's paths using a common set of core policies and a set of exceptional states for each candidate \citep{jia}. Its size is the number of core policies plus the largest number of exceptions assigned to any candidate (Definition~\ref{def:sunflower}).

\begin{theorem}[Polynomial learning at maximum sunflower size]\label{thm:sun}
For every $H\ge2$, there is a binary policy class with spanning capacity $O(H^3)$, pairwise overlap at most one, and minimum sunflower size $2^H$. On every Markov decision process (MDP) on its layers, \SC{} learns this class in $\operatorname{poly}(H,1/\eps)\log(2/\delta)$ episodes.
\end{theorem}

The policies correspond to lines in a finite plane. Two lines share at most one point, yet the lines through any point realize every binary action string. The first property makes the class easy to learn. The second forces every sunflower to be as large as the cover using all $2^H$ strings.

\subsection{Related Work}\label{sec:related}

\paragraph{Spanning capacity and online learning.}
\citet{jia} separated online interaction from simulator access at accuracies that shrink with $H$. For a constant $c>0$, $2^{-cH}<\alpha<1/(100H)$ and integers $2\le\ell\le H$ with $\alpha^{-\ell}\le2^H$, their Theorem~5 gives $\Omega(\min\{\alpha^{-\ell},2^{H/3}\})$ expected episodes at error $\alpha/16$, failure probability $1/8$, and capacity $O(H^{4\ell+2})$. There a rare context limits the value gap. In our construction each policy selects an address after seeing the context, so the best policy succeeds in every context. We combine the contextual combination lock of \citet[Section~5]{dann} with the intersection argument of \citet[Appendix~E]{jia}.

POPLER uses a given sunflower to select sampling policies \citep[Theorem~4]{jia}. \citet[Section~7]{jia} left open whether a small sunflower is necessary for sample-efficient learning, a point also noted by \citet[full version, p.~7]{kls}. \SC{} learns both the sampling policies and the splitting states from data.

\citet[Chapter~5]{liThesis} discusses a possible upper bound of $\eps^{-O(\log B)}$ times a polynomial in $H$ and $\log N$ at fixed confidence. For constant accuracy with $B=H$ and $N=2^H$, such a bound would be polynomial. Theorem~\ref{thm:fixed} gives a quasipolynomial rate.

\paragraph{Policy search and data reuse.}
In contextual bandits, a reward informs every policy prescribing the observed action \citep{agarwal}. \citet{liContextual} study instance-dependent identification costs. At capacity two we recover the worst-case binary contextual bandit rate at every horizon. Other approaches exploit low-rank policy-induced transitions \citep{dann} or analyze when first-order improvements control the optimality gap \citep{sherman}.

\citet{peshkin} use likelihood ratios to evaluate a policy from trajectories collected under others. Multiple importance sampling combines data from several policies \citep{papini}. Our estimator assigns each segment to one sampling policy even when several match it. In latent MDPs, \citet[Section~4.1]{kwon} switch policies during data collection. \SC{} runs one candidate per episode and combines segments during evaluation.

\paragraph{Coverage and exploration.}
In a fixed MDP, sum the largest visit probabilities of the state--action pairs in each layer, maximizing over candidates separately for each pair. Coverability is the largest such sum \citep{xie}. Its supremum over MDPs on the same layers equals spanning capacity \citep[Lemma~1]{jia}. At coverability two, proper deterministic algorithms can need exponentially many simulator queries even for classes closed under greedy policy improvement \citep[full version, Theorem~2]{kls}. Our capacity bound controls coverability across all transition kernels.

Exploration can exploit low-rank Bellman errors \citep{jiang}, coverage \citep{xie,liu}, or models of occupancy ratios \citep{density}. Applications include learning covers \citep{scalable}, decoding latent states \citep{duLatent} and exploring before rewards are specified \citep{jin}. \citet{chen} study terminal feedback. Our unit-gap lower bound uses a known terminal reward.

\paragraph{Access to the environment.}
Exploratory resets \citep{kakade} support policy search by dynamic programming \citep{bagnell}. A $\mu$-reset starts at a chosen layer $h$ from a state drawn from $\mu_h$. Even if each candidate's state distribution is pointwise bounded by a constant times $\mu_h$ in each layer, agnostic learning can require $2^{\Omega(H)}$ samples \citep[full version, Theorem~3]{kls}.

\citet[Theorems~2--3]{liReset} assumes the class contains an optimal policy and each one-step successor distribution is bounded by a constant times the next reset distribution. For a fixed number of actions the sample bounds are $\exp(O(\sqrt H))$ up to polynomial factors in $H,1/\eps,\log(N/\delta)$ and $\exp(\Omega(\sqrt H))$. Both reset lower bounds concern deterministic learners returning a candidate. With a local simulator one can revisit observed states. Low coverability can then suffice if the optimal action-value function belongs to a known function class \citep{mhammedi}.

\section{Preliminaries}\label{sec:prelim}

An episodic Markov decision process has $H$ finite, disjoint state layers $\X_1,\ldots,\X_H$ and a finite action set $\A$. Each episode starts with an independent draw from an unknown distribution on $\X_1$. At step $h$ the learner observes $X_h\in\X_h$ and chooses $a_h\in\A$. An unknown kernel at $(X_h,a_h)$ jointly draws a reward $R_h$ and the next state, with termination after step $H$. The trajectory is $(X_h,a_h,R_h)_{h=1}^H$. Layer $h$ has width $|\X_h|$. The return $G=\sum_{h=1}^H R_h$ lies in $[0,1]$ almost surely under every action rule. Individual rewards may be signed.

The learner knows the layers, the action set and a nonempty finite class $\Pi$ of deterministic Markov policies $\pi:\bigcup_h\X_h\to\A$. It observes complete episodes without intermediate resets and may randomize using its full history. Write $\Prob^\pi,\E^\pi$ for probability and expectation in a fresh episode under $\pi$. A policy has value $V(\pi)=\E^\pi G$ and is $\eps$-optimal relative to $\Pi$ if $V(\pi)\ge V^\star_\Pi-\eps$, where $V^\star_\Pi=\max_{\rho\in\Pi}V(\rho)$. A \emph{proper} learner returns $\piout\in\Pi$. Its guarantee is
\begin{equation}\label{eq:goal}
                 \Prob\{V(\piout)\ge V^\star_\Pi-\eps\}\ge 1-\delta ,
\end{equation}
where the probability includes the training data and the learner's randomness. Comparing to the best candidate even when its value is below the MDP optimum is called \emph{agnostic policy learning}.

A deterministic transition table $F$ specifies a start state and a successor for every state--action pair before the last layer. Write $x_h^F(\pi)$ for the state reached by $\pi$ at layer $h$.

\begin{definition}[Spanning capacity, {\citealp[Definition~1]{jia}}]\label{def:cap}
The spanning capacity of $\Pi$ is the largest number of distinct state--action pairs visited in one layer when all policies follow the same table,
\begin{equation}\label{eq:capacity}
 C(\Pi)=\max_{F,h}
 \big|\{(x_h^F(\pi),\pi(x_h^F(\pi))):\pi\in\Pi\}\big|.
\end{equation}
\end{definition}

The maximum includes tables outside the support of the true dynamics. Write $C=C(\Pi)$. For binary actions the first $h$ actions determine the pair at layer $h$, so $C\le\min\{|\Pi|,2^H\}$. For example, take all $2^n$ binary labelings of $n$ initial states and let every policy play zero thereafter. Each table starts at just one of these states, so $C=2$ for every $n\ge1$.

For binary actions, $T_B(H,N,\eps,\delta)$ is the least $T$ for which a proper learner meets \eqref{eq:goal} using at most $T$ episodes on every run. The guarantee holds for every class with $|\Pi|\le N$ and $C(\Pi)\le B$ and every MDP on its layers. The integers $N,B$ bound class size and capacity, respectively. We write $T_H$ for the case $B=H$. A sample-efficient learner uses polynomially many episodes in $H$, $1/\eps$, $\log|\Pi|$ and $\log(1/\delta)$.

A second measure describes how a common set of policies can reproduce pieces of candidate trajectories.

\begin{definition}[Sunflower, {\citealp[Definitions~3--4]{jia}}]\label{def:sunflower}
A $(K,D)$-sunflower for $\Pi$ consists of a set $\mathcal K$ of at most $K$ deterministic core policies, possibly outside $\Pi$, and a set $S_\pi$ of at most $D$ exceptional states for each $\pi\in\Pi$. For every $\pi\in\Pi$, interval $1\le h\le h'\le H$ and sequence $x_t\in\X_t$ on that interval,
\[
 \{x_{h+1},\ldots,x_{h'}\}\cap S_\pi=\varnothing
 \quad\Longrightarrow\quad
 \exists\,\rho\in\mathcal K\ \ \forall\,t\in\{h,\ldots,h'\},\quad \rho(x_t)=\pi(x_t).
\]
The first state $x_h$ may be exceptional. The matching core policy may depend on the sequence. The minimum sunflower size $\sigma(\Pi)$ is the least $K+D$ over such covers with integers $K\ge1$ and $D\ge0$.
\end{definition}

For binary actions, the $2^H$ policies that each play a fixed string cover every sequence with no exceptions. Hence $\sigma(\Pi)\le 2^H$. Theorem~\ref{thm:sun} attains this bound.

We write $\ind_E$ for the indicator of $E$. In uniform bounds, the constants in $O,\Omega,\Theta$ and the exponents in $\poly$ are universal. At fixed accuracy and confidence, constants may depend on $\eps,\delta$. A polylogarithmic bound in $H$ means $(\log H)^{O(1)}$.

\section{The Jump from Capacity Two to Three}\label{sec:small}

We prove Theorem~\ref{thm:small}. For $N\le H$ at fixed accuracy and confidence, raising the capacity bound from two to three increases the minimax cost from $\Theta(\log N)$ to $\Theta(N)$ episodes. At capacity one all policies agree, since a table can route them to any state. Any candidate then suffices.

\subsection{Shared Value Estimates at Capacity Two}\label{sec:blocks}

Assume binary actions and $C\le2$. Partition the horizon into blocks starting at layer one and at each subsequent layer of width one. All policies have the same start distribution in each block.

\begin{lemma}\label{lem:block}
Suppose the policies disagree at a state $x$. Any two policies taking the same action at $x$ agree at every state in every later layer of that block.
\end{lemma}
\begin{proof}
If two such policies disagree at a later state $y$, route all policies to $x$ and send the two action groups to distinct successors. Each subsequent layer of the block has at least two states. A single table can therefore keep the groups apart and route the first group to $y$. Its two actions at $y$ and the other group's pair give three distinct pairs in that layer.
\end{proof}

One fresh fair coin per block thus suffices to sample either continuation at the first disagreement. A second episode supplies a baseline for each block, keeping the total score bounded even with signed rewards.

\begin{algorithm}[!htb]
\caption{Policy selection at spanning capacity two}\label{alg:blocks}
\begin{algorithmic}[1]
\REQUIRE Binary class $\Pi$ with $C(\Pi)\le 2$, state layers, accuracy $\eps$ and failure probability $\delta$.
\STATE Split before every layer of width one. Set $m=\lceil8\eps^{-2}\ln(2|\Pi|/\delta)\rceil$ and $S(\pi)=0$ for all $\pi$.
\FOR{$j=1,\ldots,m$}
  \FOR{each of two independent episodes}
    \FOR{each block $i$ in order}
      \STATE Follow common actions up to the first disagreement $x_i$ or the end of the block.
      \STATE On disagreement, draw a fair bit $a_i$. Follow any $\rho\in\Pi$ with $\rho(x_i)=a_i$ through this block.
      \STATE Save the block reward sum ($Y_i$ first, $Y_i'$ second) and any first-episode choice $(x_i,a_i)$.
    \ENDFOR
  \ENDFOR
  \FOR{each $\pi\in\Pi$}
    \STATE For each $i$, set $W_i(\pi)=2\ind\{\pi(x_i)=a_i\}$ if episode one used a coin in block $i$, else $1$.
    \STATE Add $\sum_i (W_i(\pi)-1)(Y_i-Y'_i)$ to $S(\pi)$.
  \ENDFOR
\ENDFOR
\RETURN any maximizer of $S(\pi)$ over $\Pi$.
\end{algorithmic}
\end{algorithm}

Write $\E$ for expectation under Algorithm~\ref{alg:blocks}. For one pair of episodes the score
\begin{equation}\label{eq:paired}
 Z_\pi=\sum_i(W_i(\pi)-1)(Y_i-Y_i')
 \quad\text{satisfies}\quad
 \E Z_\pi=V(\pi)-\E G,\qquad |Z_\pi|\le1 .
\end{equation}

Conditional on the common prefix, $W_i(\pi)$ has mean one. By Lemma~\ref{lem:block}, doubling the weight on a match recovers the target's continuation law, so $\E[W_i(\pi)Y_i]=\E^\pi Y_i$. Independence gives $\E[(W_i(\pi)-1)Y_i']=0$. Summing proves the identity.

Each block after the first starts at a fixed state, so the Markov property and fresh coins make the block returns independent. For any fixed choice of $Y_i$ or $Y_i'$ in each block, their sum has the law of $G$. All finitely many such sums thus lie in $[0,1]$ simultaneously almost surely. Their largest and smallest values differ by $\sum_i|Y_i-Y'_i|\le1$. Since $|W_i(\pi)-1|\le1$, this proves the range bound.

The common shift $\E G$ preserves the ranking of policies. By Hoeffding's inequality the probability that any $S(\pi)/m$ differs from its mean by more than $\eps/2$ is at most $2|\Pi|\exp(-m\eps^2/8)\le\delta$. Maximizing the scores therefore gives \eqref{eq:goal} in $2m$ episodes.

The binary labelings in Section~\ref{sec:prelim} give the matching lower bound. Give each of $\lfloor\log N\rfloor$ equally likely initial states a hidden label. When a correct prediction increases the mean reward by $3\eps$, an $\eps$-optimal policy must predict at least two thirds of the labels correctly on average. Bernoulli rewards force $\Omega(\eps^{-2}\log N)$ episodes, and a single binary decision costs $\Omega(\eps^{-2}\log(1/\delta))$ at confidence $1-\delta$ (Appendix~\ref{app:small}). Together these give $T_2=\Theta(\eps^{-2}\log(N/\delta))$.

\subsection{One Test per Episode at Capacity Three and Above}\label{sec:stop}

Consider first $B=3$. Each layer has one live state. Continuing pays zero and leads to the next live state. Stopping pays once and sends the learner to a dead state with zero rewards thereafter. Candidate $i$ stops at the first live step at or after $i$ and plays zero when dead. The two live actions and the common action when dead give at most three pairs per layer under every deterministic table. For $N\le H$ the first $N$ stopping times thus serve as $N$ distinct arms. Even a learner that switches policies can observe only one stopping reward per episode.

For any $3\le B\le 2^H$, use the first $s$ actions to select one of $P=2^s$ leaves of a binary tree. Each leaf starts its own live chain, and all leaves share the dead state. A choice of leaf and stopping step specifies an arm. Set
\begin{equation}\label{eq:armcount}
 s=\lfloor\log((B-1)/2)\rfloor,\qquad
 q=\min\{N,P(H-s)\}.
\end{equation}
At $B=3$ the tree has depth zero. Each tree layer admits at most $P$ pairs and each later layer at most $2P+1\le B$. Choose any $q$ arms and give each a candidate that writes its leaf's bits from every prefix and uses its stopping rule on every live chain. Since $P\ge B/4$ and $H-s\ge 1+H-\log B$, we have $q\ge N/4$ throughout the linear regime of Theorem~\ref{thm:small}. Also $q\ge2$ since $s\le H-2$.

Hide one of the $q$ arms, denoted $w$. Stopping at any arm $i$ yields a Bernoulli reward of mean
\begin{equation}\label{eq:stopmean}
                          \mu_i=\tfrac18+3\eps\,\ind\{i=w\}.
\end{equation}
All other rewards are zero. Candidate $w$ is optimal from every state. It reaches $w$ whenever possible and secures the baseline mean from every prefix or live state where $w$ is out of reach.

A fixed output policy, even a randomized one, induces the same stopping distribution for all targets because the observations before stopping coincide. If it puts mass $u$ on $w$, its value is at most $1/8+3\eps u$. Hence $\eps$-optimality requires $u\ge2/3$. The events $A_w$ that the output puts more than half its mass on $w$ are therefore disjoint, and each has probability at least $1-\delta$ under its own target.

Let $P_w$ be the training law with target $w$ and $P_\circ$ the law with all means equal to $1/8$. Write $M_w$ for the number of episodes testing $w$ and $\E_\circ$ for expectation under $P_\circ$. Disjointness gives $\sum_wP_\circ(A_w)\le1$. The testing inequality \eqref{eq:klaverage} and the chain rule for relative entropy give
\begin{equation}\label{eq:stoptest}
 \Omega(q\log(1/\delta))
 \ \le\ \sum_w\KL(P_\circ\Vert P_w)
 =\kl(1/8,1/8+3\eps)\sum_w\E_\circ M_w
 \ \le\ O(T\eps^2).
\end{equation}
Here $\KL$ is relative entropy and $\kl$ its Bernoulli specialization. Only a test of $w$ changes the reward law, and $\sum_w M_w\le T$. All means lie in $[1/8,7/8]$, so one test contributes $O(\eps^2)$. This recovers the $q$-arm identification bound \citep{mannor}. When $N\le B(1+H-\log B)$, the resulting $\Omega(N\eps^{-2}\log(1/\delta))$ bound matches median elimination on the $N$ candidates \citep[Theorem~10]{even}, completing the proof of Theorem~\ref{thm:small}.

\section{Segment Cover}\label{sec:alg}

Algorithm~\ref{alg:blocks} can switch candidates between blocks, a freedom that can save a factor of order $H$ (Appendix~\ref{app:switch}). With wider layers, two candidates can still reach the same state by different routes. From that state they assign the same probability to every continuation on which their actions agree. \SC{} learns where such meetings occur. It runs a single candidate per episode and combines segments from different episodes when estimating values.

\begin{theorem}[General episode bound]\label{thm:upper}
For any finite action set, let $C=C(\Pi)$ and $L=\lceil\log(4HC/\eps)\rceil$. For $0<\eps,\delta<1$, \SC{} satisfies \eqref{eq:goal} using at most
\begin{equation}\label{eq:upper}
  2^{O(L+\min\{L\log C/\log L,\sqrt{HL\log C}\})}
       \log(2|\Pi|/\delta)
\end{equation}
episodes. It executes one member of $\Pi$ per episode and returns a member of $\Pi$.
\end{theorem}

The logarithmic factor in \eqref{eq:upper} pays for evaluating the entire class simultaneously. The exponential factor bounds how much data the learner needs before every candidate has enough of its trajectory covered. To obtain Theorem~\ref{thm:quasi}, use $C\le B$ and $|\Pi|\le N$. For polynomial $B$ and $1/\eps$, we have $L=\Theta(\log H)$. Hence the exponent in \eqref{eq:upper} is $O((\log H)^2/\log\log H)$.

\subsection{Choosing Where to Cut}\label{sec:eval}

For $C=1$ return any candidate. For $C\ge2$, we seek states that some policy visits often enough to supply samples of a continuation. Spanning capacity limits how many such states there can be.

Draw $F$ by sampling the initial state and, independently for each pair, one successor from its true marginal law. Write $\Prob_F,\E_F$ for probability and expectation over the table. Every policy visits each layer only once, so $d^\pi(x)=\Prob^\pi(X_h=x)=\Prob_F(x_h^F(\pi)=x)$ for $x\in\X_h$. The largest of these probabilities over $\pi$ is bounded by the probability that some candidate reaches $x$ under $F$. Summing gives the state version of \citet[Lemma~1]{jia},
\begin{equation}\label{eq:reach}
 \sum_{x\in\X_h}\max_{\pi\in\Pi}d^\pi(x)
 \le \E_F|\{x_h^F(\pi):\pi\in\Pi\}|\le C .
\end{equation}
Thus at most $C/\gamma$ states per layer have maximum visit probability at least $\gamma>0$. At any state the class uses at most $C$ actions, since a table can route all policies there.

A simulator can realize the common table by sampling each requested pair once, drawing reward and successor jointly. A table costs at most $HC$ queries and gives one return per candidate. Hoeffding's inequality over independent tables and a union bound give $O(HC\eps^{-2}\log(|\Pi|/\delta))$ queries \citep[Theorem~1]{jia}. With a fixed start and deterministic transitions the same bound holds in episodes \citep[Corollary~1]{jia}. Online with stochastic transitions, we use \eqref{eq:reach} to locate states at which trajectories can be split.

We call the states where trajectories are cut \emph{boundaries}. Write $\B$ for this set and call all other states \emph{nonboundaries}. Add a root $o$ whose unique action draws the initial state with zero reward, and a terminal state $\partial$ after step $H$. Initially $\B$ consists of $o$, $\partial$, and all states in layers of width $|\X_h|\le C$. A \emph{batch} consists of independent episodes under one policy. The learner adds states visited frequently in a batch. A fixed boundary set defines an \emph{epoch}. When a new boundary splits the old segments, the learner starts a fresh epoch.

A segment runs from one boundary $b$ up to the next boundary $b'$. It includes the action and reward at $b$ and excludes those at $b'$. During an epoch the learner maintains an ordered list of policies. An entry is \emph{registered} at a nonterminal boundary when the fraction of episodes in its batch visiting that boundary reaches the threshold $\tau$ in Section~\ref{sec:collect}. A segment is \emph{covered} if a policy registered at its start agrees with every action on it. The earliest such entry \emph{owns} that segment. Appending a policy cannot change the owner of an already covered segment.

\subsection{Estimating the Value of Covered Paths}

Fix a target $\pi\in\Pi$. Call $b$ reachable if $\pi$ visits it with positive probability. Write $\Prob_b^\pi$ and $\E_b^\pi$ for the law and expectation of a continuation from $b$ under $\pi$, and $G_b$ for its total reward. The following population quantities use only reachable boundaries and endpoints. Let $I_{b'}$ indicate that the next segment is covered and ends at $b'$, and let $Y$ be its return. Define
\[
 P_{bb'}=\E_b^\pi I_{b'},\qquad R_{bb'}=\E_b^\pi[YI_{b'}].
\]
Let $E_b$ be the event that \emph{every} remaining segment is covered. Set $u_b=\Prob_b^\pi(E_b)$ and $v_b=\E_b^\pi[G_b\ind_{E_b}]$. We suppress the dependence on $\pi$ except when comparing policies. Conditioning on the first segment and using the Markov property gives
\begin{equation}\label{eq:eval}
 \begin{aligned}
  u_b&=\sum_{b'}P_{bb'}u_{b'},\\
  v_b&=\sum_{b'}(P_{bb'}v_{b'}+R_{bb'}u_{b'}).
 \end{aligned}
\end{equation}
The terminal values are $(u_\partial,v_\partial)=(1,0)$. The factor $u_{b'}$ counts the current reward only if the suffix is covered too. At the root we therefore control the bias using the bound on the \emph{total} return,
\begin{equation}\label{eq:bias}
  0\le V(\pi)-v_o^\pi\le 1-u_o^\pi=:U_\pi .
\end{equation}

Thus the probability of encountering even one uncovered segment bounds the amount of value we might miss. This gives the learner a way to decide which policy to sample next.

We write hats for estimates. The learner evaluates every boundary and sets empty sums to zero. Let $k$ be the number of samples used per registration. For entry $j$ registered at $b$, keep its first $k$ sampled segments $\sigma_{ji}$ from $b$ with returns $Y_{ji}$. Let $A^\pi_{ji}(b')$ indicate that sample $i$ agrees with $\pi$, ends at $b'$, and is owned by $j$. Let $\reg_b$ be the set of registered indices. The row estimate is
\begin{equation}\label{eq:emp}
 \big(\widehat P_{bb'},\widehat R_{bb'}\big)
 =\sum_{j\in\reg_b}\frac1k\sum_{i=1}^k
       A^\pi_{ji}(b')\,(1,Y_{ji}).
\end{equation}
Backward substitution in \eqref{eq:eval} gives $\widehat U_\pi=1-\widehat u_o^\pi$ and $\widehat v_o^\pi$. Here $U_\pi$ is the probability that $\pi$ encounters at least one uncovered segment. On any matching path, the sampling policy and the target use the same joint reward and transition kernels. Each entry thus estimates the part of the target law that it owns. The sum in \eqref{eq:emp} assigns each matching path to exactly one entry, even if many policies agree with the target there.

For example, suppose the first registered policy agrees with a target on a set of segments of probability $1/3$ and the second agrees on all segments from the same boundary. The first supplies mass $1/3$ and the second supplies only the remaining $2/3$. At the next boundary a third policy can supply the continuation, even if it disagreed with the target before reaching that boundary.

\subsection{Learning the Cover}\label{sec:collect}

Let $\eta=\eps/4$, $\beta=2^{-8L}$, $D=4HC/\beta$, and $\tau=\eta/(4D)$, with $L$ from Theorem~\ref{thm:upper}. In this algorithm $D$ caps the number of boundaries and $J$ caps the list length within an epoch. The cutoffs $3\beta/4$ and $\tau$ govern the addition of boundaries and registration of entries, respectively. Appendix~\ref{app:accuracy} gives $k$ and $J$.

\begin{algorithm}[!htb]
\caption{\SC}\label{alg:main}
\begin{algorithmic}[1]
\REQUIRE Class $\Pi$, parameters $\eta,\beta,\tau,k,D,J$ from Appendix~\ref{app:accuracy}.
\STATE Initialize $\B$ as in Section~\ref{sec:eval} and start an empty list.
\LOOP
  \STATE Evaluate all $\pi\in\Pi$ by \eqref{eq:eval}--\eqref{eq:emp}.
  \STATE Choose $\rho\in\arg\max_{\pi\in\Pi}\widehat U_\pi$.
  \IF{$\widehat U_\rho\le 2\eta$}
    \STATE Return a maximizer of $\widehat v_o^\pi$ over $\Pi$.
  \ENDIF
  \STATE Run $\rho$ for $M=\lceil k/\tau\rceil$ complete episodes.
  \STATE Let $\widehat d(x)$ be the fraction visiting $x$.
  \STATE Set $\mathcal N=\{x\notin\B:\widehat d(x)\ge 3\beta/4\}$.
  \IF{$\mathcal N\ne\varnothing$}
    \STATE Add $\mathcal N$ to $\B$ and clear the list and its samples.
  \ELSE
    \STATE Append $\rho$ to the list.
    \FOR{each $b\in\B\setminus\{\partial\}$ with $\widehat d(b)\ge\tau$}
      \STATE Register the new entry at $b$ and store the first $k$ segments from $b$ in this batch.
    \ENDFOR
  \ENDIF
  \IF{$|\B|>D$ or the list length exceeds $J$}
    \STATE Return any member of $\Pi$.
  \ENDIF
\ENDLOOP
\end{algorithmic}
\end{algorithm}

Algorithm~\ref{alg:main} selects a candidate $\rho$ maximizing the estimated probability of an uncovered segment, breaking ties arbitrarily. Every batch either adds a boundary or extends the list.

Write $d^\rho$ and $\widehat d$ for the vectors of true and empirical visit probabilities and $\|\cdot\|_\infty$ for the largest absolute coordinate. By Lemma~\ref{lem:accuracy}, with probability at least $1-\delta$, all batches and evaluations satisfy
\begin{equation}\label{eq:accuracy}
 \begin{aligned}
 \|\widehat d-d^\rho\|_\infty &\le \tau,\\
 \max\{|\widehat U_\pi-U_\pi|,|\widehat v_o^\pi-v_o^\pi|\}
 &\le\eta/4 .
 \end{aligned}
\end{equation}

The key is that each covered segment has one owner. For fixed endpoints, suppose entry $j$ owns segments of target probability $p_j$. Its contribution to the conditional variance of $\widehat P_{bb'}$ is at most $p_j/k$. Disjointness gives $\sum_j p_j\le1$, so the sum of conditional variances is at most $1/k$ regardless of the list length. Appendix~\ref{sec:concentration} extends this argument to signed rewards and adaptive choices of the list.

On \eqref{eq:accuracy}, every new boundary is visited with probability at least $\beta/2$ by some policy. Equation~\eqref{eq:reach} therefore limits the number of boundaries to $D$. For any proposed list entry $\rho$, the absence of a new boundary implies that every nonboundary has visit probability at most $\beta$ under $\rho$. Moreover $U_\rho>2\eta-\eta/4$ before insertion. Boundaries where $\rho$ fails to register contribute at most $2D\tau=\eta/2$ in total visit probability. Consequently, with probability at least $\eta/2$ a fresh episode contains a segment that $\rho$ would own as the new entry. We call such a segment a \emph{witness} for that entry.

After insertion, only segments from unregistered starts can remain uncovered under $\rho$. Thus $U_\rho\le\eta/2$, and $\rho$ will never be selected again during the epoch. When the stopping test succeeds, \eqref{eq:bias} and \eqref{eq:accuracy} give, for a best policy $\pi^\star$,
\begin{align*}
 V(\pi^\star)-V(\piout)
 &\le U_{\pi^\star}+v_o^{\pi^\star}-v_o^{\piout}\\
 &\le 2\eta+\eta/4+2(\eta/4)<\eps .
\end{align*}

The remaining cost comes from the number of different policies that can contribute witnesses. For example, when all layers have width at most $C$, every segment consists of a single action. Under a common table $F$ the starting pair determines the owner. At most $1+HC$ entries can then have a witness. Taking expectations bounds the list length by $2(1+HC)/\eta$. Longer segments allow many more possibilities.

\subsection{From Witnesses to Spanning Capacity}\label{sec:countidea}

We bound the list length by counting the distinct action sequences that can occur between two boundaries. We use $L,\beta,\eta$ from Section~\ref{sec:collect}.

\begin{lemma}[List length]\label{lem:list}
Fix a boundary set containing $o,\partial$ and every state in layers of width at most $C$. Suppose each policy in an ordered list visits each nonboundary with probability at most $\beta$ and encounters a witness for its entry with probability at least $\eta/2$. Fix an integer $1\le s\le L$ and set $K_s=\lceil\log(C+1)/s\rceil$. The list length is at most
\begin{equation}\label{eq:Qs}
 Q_s=2^{10LK_s+2\min\{K_s2^s,Hs\}}.
\end{equation}
\end{lemma}

The parameter $K_s$ bounds the depth of a tree of successive splits. Couple all policies by the table $F$ in \eqref{eq:reach} and group their witnesses by the layers where they start and end. Two entries cannot have identical witness sequences under $F$, since the earlier entry would own both. Thus a bound on the number of possible sequences limits the list length.

Consider a tree that separates policies by testing their actions at selected states between the two boundaries. Tests use distinct states within a layer and increasing layers along a path. Each internal layer of a segment has width greater than $C$. As long as there are at most $C$ branches, one deterministic table can keep them separate and route them to their next tests. A split producing more than $C$ branches would violate Definition~\ref{def:cap}.

Try to split each group into $2^s$ subgroups, each retaining at least a $\beta$ fraction of the group. Since $2^{sK_s}>C$, some split must fail before the tree reaches $K_s$ full levels. A failed split limits how many distinct witness sequences the remaining policies can produce. At layer $t$, let $m_t$ be the largest number of actions at an available state that each retain at least a $\beta$ fraction of the original group in a single current branch. Take $m_t=1$ if no split is possible. A maximizing split adds $m_t-1$ branches, so $\sum_t(m_t-1)<2^s$ in a failed scan. Both the action at the test state and the action on the actual path can vary. Counting these two choices bounds the growth of the surviving prefixes by
\[
                         \prod_t m_t^2\le 2^{2\sum_t(m_t-1)}\le 2^{2\cdot 2^s}.
\]
Appendix~\ref{sec:list} formalizes the scan and bounds the probability lost by discarding rare actions and paths through states reserved for other tests.

Take $s=\lfloor\log L\rfloor$. Both the prefix count and the inverse retained fraction $1/\beta$ cost $2^{O(L)}$ per level. There are $O(1+\log C/\log L)$ levels, giving
\[
                     \log Q_s=O(L+L\log C/\log L).
\]
At $C=H$ and fixed accuracy this is $O((\log H)^2/\log\log H)$. Each batch either adds a boundary or extends the current list, so the number of batches is at most $D(J+1)$ with $J=\min\{|\Pi|,\min_{1\le s\le L}Q_s\}$. Multiplying by the batch size gives the first exponent in \eqref{eq:upper}. Appendix~\ref{app:budget} optimizes $s$ for the second exponent and completes the proof of Theorem~\ref{thm:upper}.

\section{The Cost of Searching over Action Sequences}\label{sec:hard}

The stopping construction in Section~\ref{sec:stop} has one arm per step on each live chain. To fit quasipolynomially many tests into the same horizon we index candidates by action sequences. A successful test must match an entire sequence. The challenge is to preserve this large search space while keeping the number of pairs small under every deterministic transition table.

\subsection{A Unit Gap from a Single Random Transition}

Fix $B=H$. Index the policies by distinct $m$-bit words $i$ and hide a target $w$. The first transition draws a column $j$ uniformly from a table with $D_0$ columns known to the learner. In this column each word has an assigned $a$-bit address $e_i(j)$. The next $a$ actions write an address $e$. A policy $\pi_i$ writes $e_i(j)$, then plays its word at that address. At every other address in column $j$, it plays zeros. We call $(j,e)$ a context.

The terminal reward is one exactly when the address is $e_w(j)$ and the test word is $w$. In every column,
\[
                         V(\pi_i)=\ind\{i=w\}.
\]
If the environment drew the address uniformly, the target would reach its assigned address with probability $2^{-a}$. Writing the address lets it do so with probability one.

\begin{table}[htbp]
\caption{Active words for a one-bit address and three columns. Policy $\pi_{10}$ writes addresses $1,0,1$ in columns $1,2,3$, respectively, and plays $10$ in all three. Any two words share an address in just one column.}
\label{tab:addresses}
\centering
\begin{tabular}{@{}cccc@{}}
\toprule
Address & $j=1$ & $j=2$ & $j=3$\\
\midrule
$e=0$ & $00,\;01$ & $00,\;\boldsymbol{10}$ & $00,\;11$\\
$e=1$ & $\boldsymbol{10},\;11$ & $01,\;11$ & $01,\;\boldsymbol{10}$\\
\bottomrule
\end{tabular}
\end{table}

During the test the state tracks whether any earlier bit was wrong. Revealing this flag would let the learner recover $w$ bit by bit. We mask it with an independent fair bit fixed for each context and position after the first. In a fresh column, each such display is therefore conditionally fair until the outcome is revealed.

With enough columns, repetitions are unlikely. On distinct columns, couple all targets to a run with zero outcomes until the first hit. This run tests at most $T$ words in $T$ episodes, and its output can favor at most one more word in a fresh column (Appendix~\ref{app:outcomes}).

\subsection{Keeping the Capacity Small}

Word $i$ is active at $(j,e)$ if $e=e_i(j)$. Many words can be active at one context (Table~\ref{tab:addresses}). We control how many are active at \emph{several} contexts simultaneously. Take
\[
 a=\lfloor(\log H)/4\rfloor,\quad
 r=\left\lfloor\frac{\log H}{32\log a}\right\rfloor,\quad m=ar.
\]
Let $D_0=2^{\lfloor H^{1/32}\rfloor}$ and choose addresses independently and uniformly for all entries. This makes a fixed word active at $2r$ specified contexts in distinct columns with probability $2^{-2m}$. A union bound gives a table on which every such intersection has fewer than $\lceil H^{1/8}\rceil$ words.

Now fix a deterministic transition table. It can change the column or address at every test step. Fix one of the at most $2^a$ paths to the test. Each time a policy plays a one in a previously unrecorded context, record that context. Each record certifies activity. After $2r$ records, fewer than $\lceil H^{1/8}\rceil$ candidates remain.

To recover a new record, specify its time and the last earlier step at which the policy played one. The time of that step, its context's index in the list and the displayed bit identify its state. Take action one there and follow zeros to the new record. If there was no earlier one, follow zeros from the start. This gives at most $m^4$ descriptions per record. For lists shorter than $2r$, one more description recovers the current pair. Thus
\[
     C\le 2^a(2r+\lceil H^{1/8}\rceil)m^{8r}\le H^{7/8+o(1)} .
\]
This mirrors the list bound in Section~\ref{sec:countidea}. Each increment of $r$ adds $a=\Theta(\log H)$ bits to the word at a cost of $O(\log m)=O(\log\log H)$ bits in the capacity bound. Thus $m=\Theta((\log H)^2/\log\log H)$. Taking $q=\min\{N,2^m\}$ words forces $\Omega(q)$ episodes, as formalized in Appendix~\ref{app:unit}.

\subsection{How Accuracy and Confidence Affect the Search}

The unit gap makes a successful test decisive. When the reward is noisy, even a learner that has found the right sequence may need to repeat it. The search cost in Theorem~\ref{thm:lower} depends on the scale
\begin{equation}\label{eq:scales}
 R_B(u)=\min\!\left\{H,\,\log(HB/u)\left(1+\frac{\log B}{\log\log(HB/u)}\right)\right\},\qquad 0<u\le1.
\end{equation}
The term $\min\{\log N,R_B(\eps)\}$ is the minimum in \eqref{eq:minimax}.

\begin{proposition}[Bounds on the episode count]\label{prop:factor}
Under the assumptions of Theorem~\ref{thm:lower}, suppose $\log(\eps^{-2}\log(1/\delta))\le B^{1/128}$. There are universal constants $c,K>0$ such that
\begin{equation}\label{eq:factor}
 \frac{c\log(1/\delta)}{\eps^2}\,2^{c\min\{\log N,R_B(\eps)\}}
 \le T_B\le \frac{K}{\eps^2}\min\!\left\{N\log(1/\delta),\,2^{K R_B(\eps)}\log(N/\delta)\right\}.
\end{equation}
In particular, if also $\log N\le cR_B(1)$, then
\begin{equation}\label{eq:linear}
                         T_B=\Theta\!\left(N\eps^{-2}\log(1/\delta)\right).
\end{equation}
For $B\ge\sqrt H$ the lower bounds hold with a fixed start, one random transition and a known terminal reward.
\end{proposition}

Equation~\eqref{eq:linear} gives the full price of trying the policies individually, including the cost of higher accuracy and confidence. Within this range, halving $\eps$ multiplies the rate by four. Reducing $\delta$ to $\delta^2$ doubles the confidence factor. Appendix~\ref{app:threeupper} derives the upper bounds from the three exploration strategies in Section~\ref{sec:results}.

For $3\le B\le(\log H)^{128}$, Section~\ref{sec:small} already supplies the lower bounds. For $(\log H)^{128}<B<\sqrt H$, the horizon offers another way to reach a useful context. Replace the address by a random tag. Give the learner repeated opportunities to see a column and a tag, but require an irrevocable commitment before testing a word. Policy $\pi_i$ waits for its assigned tag and then plays $i$. With $b_0$ tag bits and $2^{b_0+1}$ opportunities, the target sees a match with probability at least $1-e^{-2}$. Each opportunity starts from a layer with only three states, so the number of branches does not accumulate across opportunities. Taking $b_0=\lfloor(\log H)/2\rfloor$ supplies order $\log H$ context bits at low capacity.

To vary the accuracy, add $b$ tag bits in either construction and put $p=2^{-b}\ge4\eps$. This increases the number of possible contexts and allows longer words. The target now hits with probability at least $(1-e^{-2})p$. On a hit, raise the baseline mean of $1/8$ by $3\eps/p$, so the candidate's expected gain exceeds $2\eps$.

As in \eqref{eq:stoptest}, each episode gives at most one test. A test contributes $O(\eps^2/p^2)$ relative entropy. Let $q$ be the number of candidate words. For $p=1$ or $q\ge4/p$, the testing argument in Appendix~\ref{app:testing} gives
\[
                         T=\Omega(qp^2\eps^{-2}\log(1/\delta)).
\]
Increasing $b$ allows more hidden words but reduces the factor $p^2$. Appendix~\ref{sec:lower} makes this choice uniformly over the parameters and proves Theorem~\ref{thm:lower} and Proposition~\ref{prop:factor}.

\subsection{The Threshold for Polynomial Sample Complexity}\label{sec:threshold}

At $B=H$, each extra candidate can cost another trial until the class reaches quasipolynomial size. Beyond that scale, sharing keeps the episode count quasipolynomial even as the class grows exponentially. For fixed $\eps,\delta$ and $g=\log H/\log\log H$, there are constants $c,K>0$ such that for all sufficiently large $H$ and $2\le N\le2^H$,
\begin{equation}\label{eq:unit}
 c\min\{N,H^{cg}\}\le T_H\le K\min\{N,H^{Kg}\}.
\end{equation}

\begin{proof}[Proof of Theorem~\ref{thm:fixed}]
Fix $\eps,\delta$ and take $N=2^H$. For $B\ge3$ put $v=\log(HB/\eps)$. The first term in \eqref{eq:minimax} is $\Theta(\log H)$, and the minimum equals $R_B(\eps)$. Thus \eqref{eq:minimax} gives a polynomial episode count exactly when $R_B(\eps)=O(\log H)$. In this case the minimum with $H$ in \eqref{eq:scales} is inactive for large $H$. Hence $v=\Theta(\log H)$ and $\log B=O(\log v)=O(\log\log H)$. Conversely, $\log B=O(\log\log H)$ gives $v=\Theta(\log H)$ and $R_B(\eps)=O(\log H)$. Theorem~\ref{thm:small} covers $B\le2$.

For $B=H$ and $2\le N\le2^H$, we have $R_H(\eps)=\Theta(g\log H)$ and $\log(N/\delta)=O(H)$. The upper bound in \eqref{eq:factor} is therefore at most $K\min\{N,H^{Kg}\}$ for a constant $K$. The unit-gap construction in Appendix~\ref{app:unit} needs order $\min\{N,2^m\}$ episodes with $m=\Theta(g\log H)$, proving \eqref{eq:unit}. Taking $N=2^H$ gives \eqref{eq:threshold}.
\end{proof}

With $g=\log H/\log\log H$, fix $a>0$ and take $H^{ag}\le N\le 2^H$. The rate $T_H=H^{\Theta(g)}$ continues to hold at inverse-polynomial accuracy and fixed confidence. Indeed, $\log(HB/\eps)=\Theta(\log H)$ for $B=H$ in this regime, so the minimum in \eqref{eq:minimax} has order $g\log H$.

\section{Polynomial Learning from Bounded Overlap}\label{sec:sun}

The threshold in Theorem~\ref{thm:fixed} concerns the worst case over policy classes. For a given class, we can often bound the length of the list in \SC{} directly. Few shared deviations force a short list. We use this fact to exhibit a class with polynomial sample complexity and minimum sunflower size $2^H$.

\subsection{Counting Shared Deviations}\label{sec:overlap}

Fix a deterministic reference policy $\pi_0$, possibly outside $\Pi$. Define the deviation sets of each $\pi\in\Pi$ by $A_h(\pi)=\{x\in\X_h:\pi(x)\ne\pi_0(x)\}$. The hypothesis of Theorem~\ref{thm:overlap} is
\begin{equation}\label{eq:overlap}
 |A_h(\pi)\cap A_h(\rho)|\le d
 \quad\text{for every layer $h$ and all distinct $\pi,\rho\in\Pi$.}
\end{equation}

\begin{proof}[Proof of Theorem~\ref{thm:overlap}]
For $C=1$ every candidate is optimal within $\Pi$, so assume $C\ge2$.

Fix a list of $n$ distinct entries satisfying the hypotheses of Lemma~\ref{lem:list}. Draw the common table $F$. For each entry with a witness, take its first witness. Label it by the state--action pair at its first \emph{internal} deviation from $\pi_0$. If there is none, use the starting pair instead. For each $F$ there are at most $W=1+HC$ labels, including the root.

A boundary label identifies the entire segment under $F$, since all internal actions follow $\pi_0$. Only one entry can own it. A shared nonboundary label requires two policies to deviate at the same internal state. Each policy visits each nonboundary with probability at most $\beta$, so \eqref{eq:overlap} bounds the probability of a collision for a fixed pair by $Hd\beta$. If $X$ counts labeled entries and $X_\ell$ counts those with label $\ell$, Cauchy--Schwarz gives
\[
   (\E X)^2\le W\,\E\sum_\ell X_\ell^2
            \le W(\E X+n^2Hd\beta).
\]
The left side grows quadratically with the number of entries. On the right, only collisions between different entries can contribute a quadratic term. Since $\E X\ge n\eta/2$, choosing $WHd\beta\le\eta^2/8$ bounds the collision term by $(\E X)^2/2$. Thus $\E X\le2W$ and $n\le4W/\eta$. Using this bound for the list length in Appendix~\ref{app:overlap} yields the stated polynomial episode budget.
\end{proof}

\subsection{Policies Indexed by Lines}

\begin{proof}[Proof of Theorem~\ref{thm:sun}]
Let $s=2^H$ and let $\mathbb F_s$ be the field of $s$ elements. Each layer is a copy of the plane $\mathbb F_s^2$. Assign each slope $u\in\mathbb F_s$ a distinct $H$-bit string, with the zero string assigned to zero. The policy for line $v=ux+w$ plays bit $h$ of the slope's string at layer $h$ on the line and zero elsewhere. The $s$ horizontal lines give a single all-zero policy. The other $s(s-1)$ policies are distinct, since the set of points where a policy ever plays one determines its line. Two different lines share at most one point, so \eqref{eq:overlap} holds with $d=1$ relative to the all-zero policy.

Fix a deterministic table and a layer $h$. Until the first one, a trajectory follows zeros. The time of the first one thus determines its point $P$ in the plane. If all ones through $h$ occur at $P$, the first and last such times determine the pair at $h$ by following zeros after the last one. Otherwise, record the time of the first one at a different point and the time of the preceding one. The preceding one was at $P$. Following it by zeros until the recorded time recovers the second point. The two points determine the policy. Including the all-zero path gives $C\le1+H^2+H^3$, and $\log|\Pi|\le 2H$. Theorem~\ref{thm:overlap} gives the claimed episode bound.

Fix any $(K,D)$-sunflower as in Definition~\ref{def:sunflower}. For each of the $s^2$ lines, consider the $s$ paths that repeat one point on it through all layers. At least $s-D$ avoid the assigned policy's exceptional set. All horizontal lines use the same exceptional set, and the bound holds on each line separately. At any given point the $s$ lines through it have distinct slopes, so a core policy matches just one of their strings. Counting line--point incidences gives $s^2(s-D)\le Ks^2$, hence $K+D\ge s$.
\end{proof}

The example also scales to the budget $C\le H$ of Theorem~\ref{thm:fixed}. Use the first $h=\lfloor H^{1/3}/2\rfloor$ layers for the construction and a single state with a common action thereafter. For large $H$ this gives $C\le H$, $|\Pi|\le2^H$, and $\sigma(\Pi)\ge2^h$, since the sunflower condition already applies to the first $h$ layers. Under the same size and capacity limits that allow quasipolynomial worst-case complexity, this particular class is polynomially learnable despite its superpolynomial sunflower size.

\section*{AI Disclosure Statement}
ChatGPT 6.3 arstra provided the main mathematical proofs. The authors checked the proofs for correctness, revised the exposition for clarity, and take full responsibility for the paper.

\begingroup
\linespread{1}\selectfont

\endgroup
\appendix
\setlength{\parskip}{3.0pt plus 1pt minus 1pt}
\setlength{\abovedisplayskip}{6pt plus 2pt minus 3pt}
\setlength{\belowdisplayskip}{6pt plus 2pt minus 3pt}
\section{Statistical Lower Bounds}\label{app:small}

We use $\KL(P\Vert Q)=\E_P[\ln(dP/dQ)]$ when $P$ is absolutely continuous with respect to $Q$ and $+\infty$ otherwise. Write $\kl(p,q)$ for the divergence between Bernoulli laws of means $p$ and $q$. A training transcript includes all observed states, actions and rewards, the learner's random coins and its output. A learner stopping early can be padded to $T$ episodes by ignoring subsequent observations. The lower bounds allow randomized, history-dependent output policies.

\subsection{Testing Inequalities}\label{app:kl}

Two policies differing only at the first state suffice for an $\Omega(\eps^{-2}\log(1/\delta))$ lower bound. In two instances swap the means $1/2\pm 3\eps/2$ of the binary reward for the first action. All later rewards vanish. An $\eps$-optimal output chooses the better action with probability at least $2/3$, so its favored action distinguishes the two instances with error at most $\delta$. All means lie in $[1/8,7/8]$. The chain rule for relative entropy and data processing \citep[cf.][Lemma~1]{kaufmann} give
\[
        O(T\eps^2)\ge\kl(1-\delta,\delta)=\Omega(\log(1/\delta)).
\]

We will also use the following form of the same argument. Let $P_\circ$ denote a reference law and $P_w$ the law under target $w$ among $q$ possibilities. Write $\E_\circ$ for expectation under $P_\circ$. For transcript events $A_w$ with
\begin{equation}\label{eq:eventcriterion}
    q^{-1}\sum_w P_\circ(A_w)\le 1/2,\qquad P_w(A_w)\ge 1-6\delta/5\quad\text{for every }w,
\end{equation}
data processing and joint convexity give
\begin{equation}\label{eq:klaverage}
 \sum_w \KL(P_\circ\Vert P_w)
 \ge \sum_w\kl(P_\circ(A_w),P_w(A_w))
 \ge q\,\kl(1/2,1-6\delta/5)=\Omega(q\log(1/\delta)).
\end{equation}
Indeed, $1-6\delta/5\ge3/5$, and the ratio of the last binary divergence to $\log(1/\delta)$ is continuous and positive on $(0,1/3]$ with positive limit at zero.

\subsection{The Binary Labeling Lower Bound}\label{app:two}

Embed a contextual bandit as in \citet[Section~5]{dann}. Take $n=\lfloor\log N\rfloor$ equiprobable initial contexts, all $2^n$ binary labelings as policies, and identical actions and zero rewards thereafter. The optimal labeling $\theta$ has independent fair bits. The first reward is Bernoulli with mean $1/2+3\eps/2$ on a correct prediction and $1/2-3\eps/2$ otherwise. Write $P$ for the joint law of $\theta$ and training, and $Q$ for the law with fair rewards. Their divergence is $O(T\eps^2)$. Under $Q$, conditional on the output, its $n$ context-specific error probabilities against $\theta$ are independent in $[0,1]$ with means $1/2$. An $\eps$-optimal output has average error at most $1/3$. This event has probability at most $e^{-n/18}$ under $Q$ by Hoeffding's inequality and at least $2/3$ under $P$. Data processing gives
\[
                   O(T\eps^2)\ge\KL(P\Vert Q)\ge n/27-\ln 2.
\]
Combining with the two-action bound gives $\Omega(\eps^{-2}\log(N/\delta))$ for every $N\ge2$.

\subsection{Switching Candidates during Exploration}\label{app:switch}

The ability to switch candidates between blocks matters. Suppose each of $H$ candidates plays one at a different step and zero elsewhere, with one state per layer. Only action one at a hidden step pays a unit reward. Playing one throughout reveals that step in one episode. Running a single candidate per episode tests only one step, so under a uniform hidden step the probability of returning the right candidate after $T$ episodes is at most $(T+1)/H$.

\section{Analysis of Segment Cover}\label{app:accuracy}

Assume $C\ge2$ and take $L$ from Theorem~\ref{thm:upper}. Algorithm~\ref{alg:main} uses
\begin{align}
 \eta&=\eps/4, &\beta&=2^{-8L}, &D&=4HC/\beta, &\tau&=\eta/(4D),\notag\\
 \alpha&=\frac{\eta}{100D(H+2)^2}, &Z&=\frac{8D^3(|\Pi|+1)^2}{\delta}, &k&=\lceil8\alpha^{-2}\ln Z\rceil .\label{eq:parameters}
\end{align}
Set $J=\min\{|\Pi|,\min_{1\le s\le L} Q_s\}$ using \eqref{eq:Qs}. All parameters are known since $C$ can be computed by enumerating deterministic tables. Each registered start supplies $k$ segments because $M=\lceil k/\tau\rceil$.

\subsection{Uniform Accuracy under Adaptive Sampling}\label{sec:concentration}

\begin{lemma}\label{lem:accuracy}
With probability at least $1-\delta$, \eqref{eq:accuracy} holds simultaneously for every batch, every evaluated list, and every target $\pi\in\Pi$.
\end{lemma}

\begin{proof}
Conditional on the past, a batch consists of $M$ independent runs of $\rho$. Summing the variances gives
\[
 \E\|\widehat d-d^\rho\|_\infty^2
 \le \E\|\widehat d-d^\rho\|_2^2
 =M^{-1}\sum_x d^\rho(x)(1-d^\rho(x))\le H/M .
\]
By \eqref{eq:parameters}, $M\tau^2\ge k\tau\ge\max\{4H,2\ln Z\}$. Thus the expected supremum is at most $\tau/2$. Changing one episode changes it by at most $1/M$, so bounded differences give failure probability at most $e^{-M\tau^2/2}\le1/Z$.

To handle signed rewards, fix $\pi$. Conditional on reaching $b$, the preceding return is independent of $G_b$ and their sum lies in $[0,1]$. Hence almost every preceding return $h_b$ satisfies $G_b+h_b\in[0,1]$ almost surely. Choose such a shift for each reachable internal $b$. Set it to zero at unreachable states and at $o,\partial$. For a segment under $\pi$ starting at a $\pi$-reachable boundary $b$, this potential transformation \citep{ng} gives
\[
 Y'=Y+h_b-h_{b'}=(G_b+h_b)-(G_{b'}+h_{b'})\in[-1,1].
\]
In both recursions, replacing $Y$ by $Y'$ sends $v_b$ to $v'_b=v_b+h_bu_b$ by \eqref{eq:eval}. This preserves root values and, for every such $b$, gives $v'_b=\E_b^\pi[(G_b+h_b)\ind_{E_b}]\in[0,1]$.

Condition on the start of an epoch and fix reachable $b$ and endpoint $b'$. For analysis, form the registrations even for the last batch of an epoch if it would trigger a restart or a limit. Every evaluated list is a prefix of this list. For batch $j$, let $\mathcal H_j$ contain just the history through the choice of the batch policy and the indices of episodes visiting $b$. This determines registration at $b$ without conditioning on the restart decision. Given $\mathcal H_j$, the first $k$ samples at a registered $b$ are independent continuations from $b$ under the selected policy, since each visit precedes its continuation.

Let $O_j$ be the event that a segment from $b$ ends at $b'$ with owner $j$, fixing registrations through $j$. For $f=1$ or $Y'$, set $X_{ji}=A_{ji}^\pi(b')f(\sigma_{ji})$, or zero if unregistered. Equality of the segment laws on matching paths gives
\[
 \E[X_{ji}\mid\mathcal H_j]=\E_b^\pi[\ind_{O_j}f(\sigma)],\qquad
 \E[X_{ji}^2\mid\mathcal H_j]\le p_j:=\Prob_b^\pi(O_j).
\]
From a reachable row, both true and sampled matching paths end at reachable states almost surely. On every prefix, disjointness gives $\sum_j p_j\le1$, and the conditional means sum to the true covered coordinate.

Put $e_j=k^{-1}\sum_i(X_{ji}-\E[X_{ji}\mid\mathcal H_j])$, with $e_j=p_j=0$ after the epoch. For $|\lambda|\le k/2$, each centered summand times $\lambda/k$ lies in $[-1,1]$. Conditional independence and $e^z\le1+z+z^2$ on this interval yield
\[
 \E[e^{\lambda e_j}\mid\mathcal H_j]\le (1+\lambda^2p_j/k^2)^k\le e^{\lambda^2p_j/k}.
\]
Each past increment and its variance bound are measurable with respect to the next batch history. Iterating gives $\E\exp(\lambda\sum_{j\le r}e_j-\lambda^2\sum_{j\le r}p_j/k)\le1$ for each prefix $r$. Taking $\lambda=\pm k\alpha/2$ bounds the probability of error above $\alpha$ by $2e^{-k\alpha^2/4}$. Each restart adds a boundary, and each continuing batch adds an entry. A union bound over at most $D$ epochs, $|\Pi|+1$ batches each, $|\Pi|$ targets, $D^2$ pairs, and two coordinates gives total failure probability
\[
 D(|\Pi|+1)\big[Z^{-1}+4|\Pi|D^2e^{-k\alpha^2/4}\big]\le 5D^3(|\Pi|+1)^2/Z<\delta .
\]

On the complementary event, each reachable row of $P$ and the transformed reward matrix has $\ell_1$ error at most $\xi=D\alpha$ and true norm at most one. Let $e_u(t),e_v(t)$ be the maximal errors of $u,v'$ over reachable boundaries with at most $t$ actions left. Subtracting the recursions in \eqref{eq:eval} and using $u_b,v'_b\in[0,1]$ gives
\[
 e_u(t)\le(1+\xi)e_u(t-1)+\xi,\quad
 e_v(t)\le(1+\xi)(e_v(t-1)+e_u(t-1))+2\xi .
\]
Starting at zero, induction gives $e_u(t)\le a_t$ and $e_v(t)\le(t+1)a_t$ for $a_t=(1+\xi)^t-1$. Since $t\le H+1$ including the root, $(t+1)a_t\le 2t(t+1)\xi\le\eta/4$.
\end{proof}

\subsection{Episode Budget}\label{app:budget}

\begin{proof}[Proof of Theorem~\ref{thm:upper}]
On the event of Lemma~\ref{lem:accuracy}, \eqref{eq:reach} gives $|\B|\le 2+HC+2HC/\beta\le D$. By the argument in Section~\ref{sec:collect}, every proposed insertion has witness probability at least $\eta/2$, and every nonboundary has visit probability at most $\beta$ under each entry. Lemma~\ref{lem:list} therefore applies to the list \emph{including} the proposed insertion. Since entries never repeat within an epoch, the list has length at most $J$. The two limits in Algorithm~\ref{alg:main} are never exceeded on this event. Each batch adds a boundary or an entry, so the stopping test eventually succeeds and \eqref{eq:goal} follows from Section~\ref{sec:collect}.

On every run the limits allow at most $D(J+1)$ batches. By \eqref{eq:parameters}, $D\le2^{9L}$ and $\eps^{-1}\le2^L$, so $D(J+1)\lceil k/\tau\rceil\le 2^{O(L)}(J+1)\log(2|\Pi|/\delta)$. Write $x=\log C$ and note $K_s=O(1+x/s)$. Taking $s=\lfloor\log L\rfloor$ in \eqref{eq:Qs} gives $2^s\le L$ and $\log Q_s=O(L+Lx/\log L)$. If $Lx\ge H$, take $s=\lceil\sqrt{Lx/H}\rceil\le L$ to get $\log Q_s=O(L+Lx/s+Hs)=O(L+\sqrt{HLx})$. If $Lx<H$, use $s=1$ and the term $K_s2^s$ to get $\log Q_s=O(L+Lx)=O(L+\sqrt{HLx})$. The minimum gives \eqref{eq:upper}.
\end{proof}

\subsection{Parameters for the Overlap Bound}\label{app:overlap}

Under \eqref{eq:overlap}, run Algorithm~\ref{alg:main} with
\[
 L=\lceil\log(4HC(d+1)/\eps)\rceil,\qquad
 W=1+HC,\qquad J=\min\{|\Pi|,\lceil 4W/\eta\rceil\}
\]
and \eqref{eq:parameters}. The bound $d$ can be computed from $\Pi$ and the reference policy, or minimized by enumeration. The choice of $L$ gives
\[
 WHd\beta \le 2H^2C(d+1)\left(\frac{\eps}{4HC(d+1)}\right)^8\le \eta^2/8.
\]
Lemma~\ref{lem:accuracy} still applies, since its proof uses only $J\le|\Pi|$ and the parameter inequalities in \eqref{eq:parameters}. On its success event each proposed list has distinct entries by Section~\ref{sec:collect}. The count in Section~\ref{sec:sun} therefore gives the stated limit $J$. The resulting budget is $2^{O(L)}(J+1)\log(2|\Pi|/\delta)$ on every run by Appendix~\ref{app:budget}.

\section{Proof of the List Length Bound}\label{sec:list}

To prove Lemma~\ref{lem:list}, fix $s$, set $b_s=2^s$ and $K=K_s$, and couple all trajectories by drawing $F$ as in \eqref{eq:reach}. For each entry choose first and last action layers $0\le p\le q\le H$ of a witness interval with probability at least $\eta/(2(H+1)^2)\ge 2^{-5L}$. Such a pair exists by averaging, with layer zero denoting the root. Group entries by $(p,q)$ and fix one group $S_0$.

For fixed $F$, the witnesses in $S_0$ have distinct state--action sequences, since the earlier of two identical witnesses would own both. Every layer $p+1,\ldots,q$ has width greater than $C$, as it contains an internal state of a segment.

\subsection{Action Tests and Deterministic Dynamics}

A test at a state branches on the action prescribed by a policy. Form a tree of tests in layers $p+1,\ldots,q$, with strictly increasing layers along paths and distinct states reserved for tests in the same layer. Each leaf must contain a policy satisfying all tests on its path.

Such a tree has at most $C$ leaves. Otherwise, extend leaves to layer $q$ without splitting and consider the first layer with more than $C$ outgoing branches. Up to this layer at most $C$ branches enter each layer. Assign them distinct states, respecting the reserved tests, which is possible by the width bound. A single deterministic table $F'$ can route all policies to the first test, send each retained action to its child, and ignore actions between tests. At the first crossing, different branches then give distinct state--action pairs realized by leaf policies, contradicting \eqref{eq:capacity}.

\subsection{Expanding a Leaf}

An expansion attempts to replace a leaf by $b_s$ leaves using one or more tests. Expand leaves of depth less than $K$ one at a time, counting depth in expansions. Some attempt must fail, since a complete tree of depth $K$ would have $b_s^K>C$ leaves.

At expansion depth $j$, a leaf carries a block $S$, a layer $\ell$, and subevents $E_i$ of the chosen witness events with $\Prob_F(E_i)\ge\omega_j:=2^{-5L-j}$. Let $P$ bound, for every $F$, the number of distinct witness prefixes through the action at $\ell$ among entries with $F\in E_i$. A prefix starts with the pair at layer $p$ and omits all earlier states and actions. Under a fixed $F$ its last pair determines the next state. Initially $S=S_0$, $\ell=p$, the $E_i$ are the chosen events, and $P=C$ by \eqref{eq:capacity}.

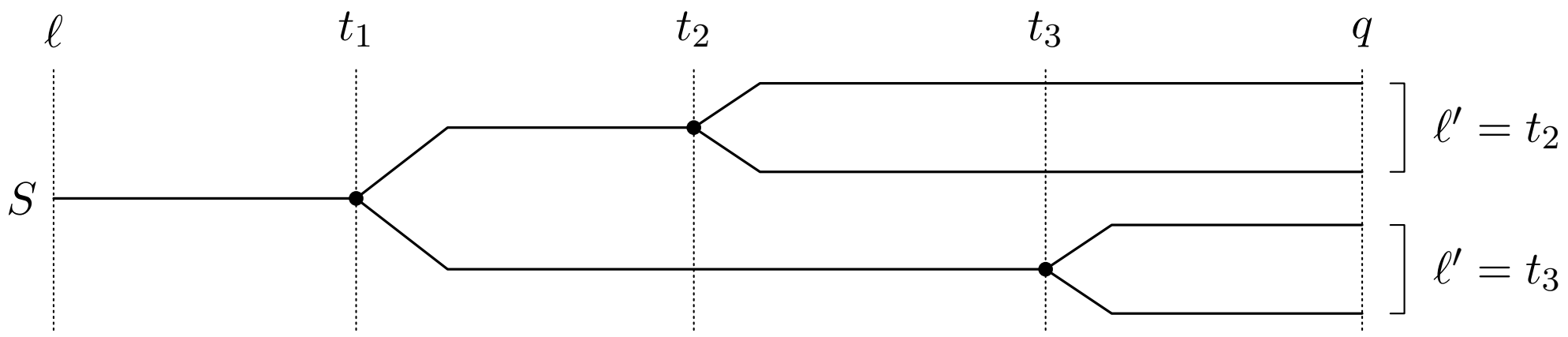
\begin{figure}[htbp]
\centering
\begin{tikzpicture}[x=1.18cm,y=1.06cm,font=\normalsize,line cap=round,line join=round]
 \foreach \x/\lab in {0/\ell,2.15/t_1,4.55/t_2,7.05/t_3,9.3/q}{
   \draw[thin,densely dotted] (\x,-1.04)--(\x,1.04);
   \node[above] at (\x,1.07) {$\lab$};
 }
 \draw[semithick] (0,0) node[left] {$S$} -- (2.15,0)
    --(2.8,.56)--(4.55,.56)--(5.02,.91)--(9.3,.91);
 \draw[semithick] (4.55,.56)--(5.02,.21)--(9.3,.21);
 \draw[semithick] (2.15,0)--(2.8,-.56)--(7.05,-.56)--(7.52,-.21)--(9.3,-.21);
 \draw[semithick] (7.05,-.56)--(7.52,-.91)--(9.3,-.91);
 \foreach \x/\y in {2.15/0,4.55/.56,7.05/-.56}{\fill (\x,\y) circle (1.75pt);}
 \draw[thin] (9.5,.91)--(9.6,.91)--(9.6,.21)--(9.5,.21);
 \draw[thin] (9.5,-.21)--(9.6,-.21)--(9.6,-.91)--(9.5,-.91);
 \node[right] at (9.69,.56) {$\ell'=t_2$};
 \node[right] at (9.69,-.56) {$\ell'=t_3$};
\end{tikzpicture}
\caption{One expansion with $b_s=4$. The scan reaches four blocks at $t_3$. The two upper blocks keep the data saved at $t_2$, so their next scans begin at $t_2+1$. The lower blocks begin at $t_3+1$.}
\label{fig:scan}
\end{figure}

Call states used by tests in the existing tree \emph{reserved}. Start with one block $S$ and $G_i=E_i$. Scan $t=\ell+1,\ldots,q$. The scan uses the law of $F$, so its choices are common to all realizations.
\begin{enumerate}

\item Remove entries with $\Prob_F(G_i)<\omega_j/2$, keeping even empty blocks. At an unreserved state of layer $t$, an action is \emph{heavy} in a block if at least $\beta|S|$ of its remaining entries choose it. All other actions are \emph{light}. The threshold uses the original size $|S|$ throughout the scan.
\item Let $m_t$ be the maximum of one and the heavy-action counts over these states and blocks. If $m_t\ge2$, test a maximizing block at a maximizing state. Keep one child per heavy action and discard the other entries in that block. Save each child's members, events $G_i$, and layer $t$ at creation. Upon reaching at least $b_s$ blocks, retain any $b_s$ with their saved data, reserve the tests on their paths, and stop.
\item If the scan continues, for each remaining $i$ restrict $G_i$ to tables where its actual state at $t$ is unreserved and its actual action is heavy in its block from before step~2.
\end{enumerate}
If fewer than $b_s$ blocks remain after layer $q$, the expansion fails. Splitting replaces the parent's saved block with disjoint child blocks. Later deletions leave the saved data unchanged, so the surviving snapshots are disjoint and nonempty (Figure~\ref{fig:scan}).

\subsection{Counting Prefixes and Surviving Witnesses}

Fix $F$. After $u$ layers with fewer than $b_s$ blocks, count pairs of a current block and a witness prefix for entries with $F\in G_i$. Each pair has at most $m_t$ child blocks and at most $m_t$ possible actions at the actual state determined by its prefix. Both choices matter. If the test is at $x$ but the prefix leads to $y$, policies may realize all four binary pairs $(\pi(x),\pi(y))$. Since the block count increases by $m_t-1$ and $\log m_t\le\min\{m_t-1,s\}$, the number of pairs is at most
\begin{equation}\label{eq:prefix}
   P\prod_{t=\ell+1}^{\ell+u}m_t^2\le P\,2^{2\min\{b_s,su\}} .
\end{equation}
For a child saved at $t$, denote its block, layer and prefix bound by $S^\prime,\ell^\prime,P^\prime$. Its test action is fixed. Apply \eqref{eq:prefix} through $t-1$ and allow all $C$ possible actions at the actual state at $t$, since saving precedes step~3. Step~1 guarantees probability at least $\omega_j/2=\omega_{j+1}$, and heaviness gives
\begin{equation}\label{eq:child}
 |S'|\ge\beta|S|,\qquad \ell'=t,\qquad P'=PC\,2^{2\min\{b_s,s(t-1-\ell)\}} .
\end{equation}

Consider a failed expansion at depth $j<K$. Initially $\sum_i\Prob_F(G_i)\ge\omega_j|S|$. Step~1 loses at most $\omega_j|S|/2$ in total, as each entry is removed at most once. Step~2 discards fewer than $\beta|S|$ entries per light action at one state, at most $C\beta|S|$ per layer.

For step~3, at most $C$ tests are reserved per layer because their descendant leaves are disjoint. On the witness event the actual state is a nonboundary, so reserved states cost at most $C\beta|S|$ per layer. For each $F$ there are at most $C$ actual state--action pairs per layer. In each of fewer than $b_s$ blocks, a pair whose action is light accounts for fewer than $\beta|S|$ entries. Averaging over $F$ gives a further loss of at most $b_s C\beta|S|$ per layer. Since $j<K\le L$, $b_s\le2^L$, and $HC\le2^{L-2}$, the expected number of survivors is at least
\[
 |S|\big(\omega_j/2-HC(b_s+2)\beta\big)\ge |S|\omega_j/4 .
\]

For fixed $F$, the survivors have distinct full witnesses, so \eqref{eq:prefix} at $q$ bounds their number. Iterating \eqref{eq:child} gives $|S|\ge\beta^j|S_0|$. The $j$ prefix bounds and the final scan concern disjoint intervals. If their lengths are $u_1,\dots,u_{j+1}$, then $\sum_i\min\{b_s,su_i\}\le\min\{(j+1)b_s,Hs\}$. Comparing the expected number of survivors with the bound for each table gives
\[
 \tfrac14\omega_j\beta^j|S_0|\le C^{j+1}2^{2\min\{(j+1)b_s,Hs\}} .
\]
For every $j<K$, we have $\omega_j^{-1}\le2^{6L}$ and $\beta^{-1}=2^{8L}$, so
\[
 4(H+1)^2\omega_j^{-1}\beta^{-j}C^{j+1}
 \le2^{(9j+9)L}\le2^{10LK}.
\]
Summing over at most $(H+1)^2$ groups gives $Q_s$ in \eqref{eq:Qs} and proves Lemma~\ref{lem:list}.\hfill$\square$

\section{General Minimax Bounds}\label{sec:lower}

We prove Theorem~\ref{thm:lower} and Proposition~\ref{prop:factor}, including the unit-gap construction in Theorem~\ref{thm:fixed}. We use the testing inequalities in Appendix~\ref{app:kl} and abbreviate the two statistical factors as
\[
 \Lambda=\eps^{-2}\log(1/\delta),\qquad
 \Lambda_N=\eps^{-2}\log(N/\delta).
\]
For $B\ge3$ write $v=\log(HB/\eps)$, $R=R_B(\eps)$ and $S=\min\{\log N,R\}$ using \eqref{eq:scales}.

\subsection{Three Upper Bounds for General Capacities}\label{app:threeupper}

Median elimination applied to the return of each policy uses $O(N\Lambda)$ episodes \citep[Theorem~10]{even}. Alternatively, for binary actions, take independent uniform actions throughout each episode \citep[p.~4]{jia}. Then $2^H G$ times the indicator of agreement with $\pi$ on all observed actions is unbiased for $V(\pi)$. This variable is in $[0,2^H]$ with second moment at most $2^H$. Bernstein's inequality and a union bound over $\Pi$ give a budget $O(2^H\Lambda_N)$ for estimating every value within $\eps/2$.

Finally, in Theorem~\ref{thm:upper} we have $L\le v+3$ and $\log C\le\log B$. The first term in the minimum in \eqref{eq:upper} therefore yields $2^{O(v(1+\log B/\log v))}\Lambda_N$ episodes, using monotonicity of $t/\log t$ for $t\ge3$. Taking the better of the last two bounds yields $2^{O(R)}\Lambda_N$. Together with median elimination this proves the upper side of \eqref{eq:factor} for all $\eps,\delta$ under consideration. Since $\Lambda\le\Lambda_N$, taking logarithms gives the upper side of \eqref{eq:minimax}.

\subsection{Reduction to the Main Parameter Range}

Set $x=\log B$, $y=\log H$ and $z=\log(1/\eps)$, so $v=x+y+z$.

For $B\le y^{128}$ we have $x\le128\log y$ and $R=O(y+z)$. Equations~\eqref{eq:armcount} and~\eqref{eq:stoptest} give $\log(1+T_B)=\Omega(\log\Lambda+\min\{\log N,y\})$, which together with $T_B\ge T_2$ proves the lower bound in \eqref{eq:minimax}. If $\log\Lambda\le B^{1/128}$ as well, then $2z\le y$ and $R_B(1)\le R=O(y)$. Hence stopping gives \eqref{eq:factor} and \eqref{eq:linear} for small enough $c$.

For $B>y^{128}$ and $\log\Lambda>B^{1/128}$ we have $y<\log\Lambda$, $x<128\log\log\Lambda$ and $2z\le\log\Lambda$. Monotonicity of $t/\log t$ for $t\ge3$ gives $R=O(\log\Lambda)$, so $T_B\ge T_2$ suffices for \eqref{eq:minimax}. It remains to treat
\begin{equation}\label{eq:large}
                     B>y^{128},\qquad \log\Lambda\le B^{1/128}.
\end{equation}

\subsection{Parameters and a Public Table}\label{sec:construction}

Let $a$ count address bits and $b_0$ count initial tag bits. We add $b$ more tag bits to control precision.
\begin{equation}\label{eq:regimes}
 (a,b_0,M)=
 \begin{cases}
  (\lfloor x/4\rfloor,0,1) & x\ge y/2\quad\text{(one opportunity)},\\
  (0,\lfloor y/2\rfloor,2^{1+\lfloor y/2\rfloor}) & x<y/2\quad\text{(waiting)} .
 \end{cases}
\end{equation}
Here $M$ counts opportunities per episode and $l\in\{1,\dots,M\}$ indexes them. Each opportunity lets the learner see a new context and decide whether to test a word. With a single opportunity, the test is mandatory. For any integer $0\le b\le\min\{z-2,(\log N)/8,H/8\}$, set
\begin{equation}\label{eq:address}
 d=a+b_0+b,\quad r=\left\lfloor\frac{x}{32\log d}\right\rfloor,\quad
 m=\min\{dr,\lfloor H/2\rfloor\},\quad q=\min\{N,2^m\},\quad p=2^{-b}.
\end{equation}
For large $H$, \eqref{eq:large} gives $d\le B^{1/128}$ since $a\le x/4$, $b_0\le y/2$ and $b\le z\le B^{1/128}/2$. Thus $4\le r\le d$, where the upper bound uses $x\le 4(d+1)$. In particular $m\le d^2\le B^{1/64}$ and $m\ge4b$. In the first case $a+m+2\le H$ since $x\le H$. In the second case $B<\sqrt H$, so $M(m+2)+1\le 2\sqrt H(H^{1/128}+2)+1\le H$.

Choose $q$ distinct $m$-bit words $\I$. In each of $D_0=2^{\lfloor B^{1/32}\rfloor}$ columns $j$, a public table assigns to each $i\in\I$ a tag $u_i(j)$ of $b_0+b$ bits and an address $e_i(j)$ of $a$ bits. A field of length zero is empty. Word $i$ is active at context $(j,u,e)$ if $(u,e)=(u_i(j),e_i(j))$.

There is a table for which fewer than $k_0=\lceil B^{1/8}\rceil$ words are active at any $2r$ distinct contexts simultaneously. Draw the assignments independently and uniformly. Two distinct contexts in the same column have no common active word. For $2r$ distinct columns a violation fixes $2rk_0$ independent assignments. A union bound over the words and contexts gives probability at most
\[
      2^{mk_0}(D_0\,2^d)^{2r}2^{-2rdk_0}
      \le 2^{-drk_0+2r(\log D_0+d)}=o(1),
\]
since $m\le dr$ and $\log D_0=o(k_0)$. Fix a table with this property.

\subsection{Dynamics, Rewards, and Policies}\label{app:dynamics}

Fix a target $w\in\I$. Every opportunity starts with one ready state and at most two states carrying an earlier outcome. Initially ready, the process draws an independent uniform column $j$ and tag $u$ from the ready state under either action. All candidates play zero there.

With one opportunity, the next $a$ actions write the address $e$. The state contains $j,u$ and the current prefix. Policy $\pi_i$ writes the bits of $e_i(j)$ regardless of the prefix. Testing follows immediately.

With waiting, action zero after seeing $(j,u)$ skips to the next opportunity through waiting states, or gives a miss on the last skip. Action one commits to a test whose result determines the episode's outcome. Policy $\pi_i$ commits exactly when $u=u_i(j)$. There is no address.

During the test let $c=(j,u,e)$. At test position $t$ the state displays $(c,z_t)$, with the layer specifying the opportunity $l$ and position $t$. The initial display is $z_1=0$. For each $(l,c)$ fix masks $\theta_{l,t,c}$ with $\theta_{l,1,c}=0$. The bit $f_t=z_t\oplus\theta_{l,t,c}$ records a previous wrong action. We use $\oplus$ for addition modulo two and $\lor$ for logical disjunction. For test action $v_t$ let
\[
 f_{t+1}=f_t\lor\ind\{v_t\ne w_t\}\quad(t\le m),\qquad
 z_{t+1}=f_{t+1}\oplus\theta_{l,t+1,c}\quad(t<m).
\]
A hit requires $f_{m+1}=0$ and $w$ active at $c$. All other outcomes are misses. Policy $\pi_i$ plays bit $i_t$ at every context active for $i$ and zero elsewhere. It plays zero in waiting and outcome states. Once the outcome is determined it is copied through layer $H$. The only reward is the terminal outcome bit.

In this appendix $h$ denotes the increase in mean reward from a hit. Set $h=3\eps/p\le3/4$ for the statistical lower bound. With one opportunity, fix two bits for each column by drawing independent uniform $U_j$ on $[0,1]$ and setting
\[
       B_{j,0}=\ind\{U_j\le 1/8\},\qquad B_{j,1}=\ind\{U_j\le 1/8+h\}.
\]
A miss gives $B_{j,0}$ and a hit gives $B_{j,1}$, fixed throughout training. With waiting, draw a fresh outcome after the test or the final skip. Its mean is $1/8+h$ on a hit and $1/8$ on a miss.

The target policy $\pi_w$ is optimal from every state. With one opportunity, a hit weakly improves the outcome in each column. Policy $\pi_w$ completes the correct address whenever its prefix still permits one. Once a tag, address or test prefix is wrong, no remaining action in that test can produce a hit. With waiting, committing on a matching tag and playing $w$ gives the largest attainable mean. On any other tag, waiting weakly improves on the baseline mean. In both cases $\pi_w$ completes every feasible test correctly. Its hit probability $\rho$ obeys
\begin{equation}\label{eq:rho}
   \rho=p\quad(M=1),\qquad
   \rho=1-(1-p\,2^{-b_0})^M\ge 1-e^{-2p}\ge(1-e^{-2})p\quad(M>1).
\end{equation}

\subsection{Capacity under Arbitrary Deterministic Tables}\label{app:capacity}

Fix a deterministic table $F$. It may change the column or context at every layer, or send a waiting or outcome state back into the test. Each opportunity starts with at most three states where all policies agree. There are at most $3\cdot2^a$ possible paths from these states through the address steps, or six through the commitment action. This count starts anew at every opportunity, irrespective of the number of paths that reached its first layer.

Fix a resulting start for the $m$ test layers and a time $t\le m$. Adapt the record argument of \citet[Appendix~E.4]{jia}. Record a context the first time the policy plays a one there, stopping at $t$ or after $2r$ records. Every recorded context is active for the policy, since waiting and outcome states always take action zero.

To reconstruct a new record, specify its time and the last earlier one. For that earlier one, its time, its context's index among previous records, and its displayed bit specify the entire state. Take action one there and then follow zeros under $F$ to the new record. If there was no earlier one, follow zeros from the test start. Thus at most $Q=m(1+4rm)$ encodings suffice per record.

For a list of length $j<2r$, specify also the last one through $t$ in the same manner, allowing the case with no ones. The pair at $t$ is then determined, giving at most $Q^{j+1}\le Q^{2r}$ possibilities for each length. A full list leaves fewer than $k_0$ possible policies by the intersection property. Summing over lists and starts, including the narrower intervening layers, gives
\begin{align}
 C &\le 6\cdot 2^a(2r+k_0)Q^{2r},\notag\\
 \log C &\le a+\log(6(2r+k_0))+8r\log m
       \le (1/4+1/8+1/2+o(1))x < x .\label{eq:capbound}
\end{align}
Here $Q\le m^4$ for large $H$ since $r\le m$, and $8r\log m\le16r\log d\le x/2$. This proves $C\le B$.

\subsection{What an Arbitrary Output Policy Can Achieve}\label{app:outcomes}

We analyze the statistical construction and its unit-gap specialization together. Draw all masks at positions $t\ge2$ as independent fair bits. With one opportunity, the column outcomes are either the fixed bits above or, for the unit gap, $(B_{j,0},B_{j,1})=(0,1)$ with $b=0$. In the latter case set $h=1$ in the value comparison below. The guarantee \eqref{eq:goal} holds on each fixed instance and thus after averaging over these draws for each target.

We may assume $T\le D_0^{1/4}$, since $q\Lambda\le 2^{m+B^{1/128}}=o(D_0^{1/4})$. Pre-draw a column for every opportunity in every episode, including any unused after commitment. Let $\mathcal D$ be the event that within each opportunity index $l$ the $T$ columns are distinct. Then
\[
                \Prob(\mathcal D)\ge1-M\binom{T}{2}/D_0=1-o(1),
\]
because $\log D_0\ge y^4-1$ and $M\le2\sqrt H$. Let $P_w$ be the training law given $\mathcal D$, including the padded columns for analysis. These extra variables are hidden from the learner. Every test display after the first is conditionally fair even under adaptive actions, since its mask is unused. Until an outcome is shown, all targets therefore have identical observation laws given the actions.

Fix a transcript and run its output policy in a hypothetical episode with uniform columns and tags and fresh fair displays after the first test position. Let $s_w$ be the probability of committing to the word $w$ and playing it in a context active for $w$, including any randomness used by the policy. With one opportunity, commitment is automatic. The policy takes at most one test, so $\sum_w s_w\le1$. Write $A_w=\{s_w>p/2\}$. We claim
\begin{equation}\label{eq:test}
                               P_w(A_w^c)\le 6\delta/5.
\end{equation}

Let $\mathcal H$ be the information generated by the transcript and all hidden variables in the sampled opportunity--column pairs. The other pairs remain independent with their original laws. Write $X=V(\pi_w)-V(\piout)$. Redrawing the hidden variables everywhere gives mean gap $h(\rho-s_w)$, since a hit raises the mean by $h$ and the pre-outcome displays have exactly the hypothetical law. Changing the hidden variables in one pair $(l,j)$ affects each policy's value by at most $1/D_0$, the probability that its pre-drawn column in opportunity $l$ equals $j$. At most $MT$ pairs have been fixed. Thus
\begin{equation}\label{eq:gapcond}
   \E[X\mid\mathcal H]\ge h(\rho-s_w)-2MT/D_0,\qquad
   \operatorname{Var}(X\mid\mathcal H)\le4M/D_0.
\end{equation}
For the variance inequality, reveal the remaining pairs one at a time. Each increment of the conditional expectation is bounded by $2/D_0$ and there are at most $MD_0$ orthogonal increments.

On $A_w^c$, \eqref{eq:rho} gives $h(\rho-s_w)\ge3(1/2-e^{-2})\eps>1.09\eps$ for the statistical construction. For the unit gap the bound is $1/2$. We have $2MT/D_0=o(\eps)$ and $M/(D_0\eps^2)=o(1)$ uniformly by \eqref{eq:large}. Chebyshev's inequality therefore gives $\Prob(X>\eps\mid\mathcal H)\ge1-o(1)$ on $A_w^c$. It follows that
\[
                   \delta\ge\Prob(\mathcal D)(1-o(1))P_w(A_w^c),
\]
which proves \eqref{eq:test} without an additive loss in the failure probability.

\subsection{One Statistical Test per Episode}\label{app:testing}

Let $P_\circ$ be the statistical training law given $\mathcal D$ with baseline outcomes. At most $2/p$ events $A_w$ hold per transcript, and at most one if $p=1$. For $b\ge1$, \eqref{eq:address} gives $\log q\ge4b$, so $q\ge4/p$. This and \eqref{eq:test} imply \eqref{eq:eventcriterion}.

Let $M_w$ count episodes playing word $w$ in a test with the matching tag and address. Only the outcome law on such episodes changes between $P_\circ$ and $P_w$. With one opportunity the fixed column outcomes have the specified Bernoulli marginals under $\mathcal D$. With waiting the Bernoulli draw occurs after the committed test or when the final opportunity is skipped. All columns, tags, actions and masked displays have the same conditional kernels in the two experiments. The chain rule, $\sum_w M_w\le T$, and $h\le3/4$ give
\[
     \sum_w\KL(P_\circ\Vert P_w)
        =\kl(1/8,1/8+h)\sum_w\E_\circ M_w
        \le O(T\eps^2/p^2).
\]
Comparing with \eqref{eq:klaverage} gives
\begin{equation}\label{eq:familylower}
                             T=\Omega(qp^2\eps^{-2}\log(1/\delta)).
\end{equation}

\begin{proof}[Completion of Theorem~\ref{thm:lower} and Proposition~\ref{prop:factor}]
Choose $b=\min\{\lfloor z-2\rfloor,\lfloor(\log N)/8\rfloor,\lfloor H/8\rfloor\}$. Then $qp^2\ge\sqrt q$ since $\log q\ge4b$. To bound the word length, note that $a+b_0=\Theta(x+y)$ in both cases of \eqref{eq:regimes}. If the accuracy term determines $b$, then $d=\Theta(v)$, $r=\Theta(x/\log v)$ and $x/\log v=\Omega(1)$ by \eqref{eq:large}. Hence $m=\Theta(R)$ by \eqref{eq:address}. If either other term determines $b$, then $d\ge1+b\ge\min\{\log N,H\}/8$. Consequently $m=\Omega(\min\{\log N,H\})$ since $r\ge4$. In both cases $\log q=\Omega(S)$. Equation~\eqref{eq:familylower} gives \eqref{eq:factor}. Taking logarithms and using the capacity-two lower bound yields \eqref{eq:minimax}.

Setting $b=0$ gives $p=1$ and $m=\Theta(R_B(1))$. If $\log N\le cR_B(1)$ for small enough $c$, then $q=N$ and \eqref{eq:familylower} matches median elimination, proving \eqref{eq:linear}.

Finally, $B\ge\sqrt H$ implies $B>y^{128}$ for large $H$ and selects one opportunity in \eqref{eq:regimes}. For the $\log\Lambda_N$ term, draw the two-action test outcome at the first transition and copy it to the terminal reward, giving $\Omega(\Lambda)$. Alternatively draw the context in Appendix~\ref{app:two} at the first transition and let the second action set the terminal bit to the correctness indicator. Using fair bits as a reference gives divergence $\ln 2$ per episode and thus $\Omega(\log N)$ for large $N$. The two-action test covers small $N$. Both classes have capacity two and $\log\Lambda_N\le\log\Lambda+\log(1+\log N)$.
\end{proof}

\subsection{The Unit-Gap Family}\label{app:unit}

\begin{proof}[Unit-gap bound in Theorem~\ref{thm:fixed}]
For $B=H$ and fixed $\eps,\delta$, \eqref{eq:large} holds for large $H$. Use one opportunity, $b=0$ and unit-gap outcomes. In every column $\pi_i$ writes $e_i(j)$ and plays $i$, yielding $\ind\{i=w\}$. Only the first transition is random.

Under $\mathcal D$, share the learner's coins, columns and fair displays with a run whose outcomes are zero. Its transcript agrees with that for $w$ until testing $w$ at the correct address. It tests at most $T$ targets and its output satisfies at most one $A_w$. Thus \eqref{eq:test} gives $3q/5\le\sum_w P_w(A_w)\le T+1$, so $T\ge q/10$ for $q\ge2$. Here $q=\min\{N,2^m\}$ and $m=\Theta((\log H)^2/\log\log H)$. Since $m=\Theta(g\log H)$, this gives the lower bound in \eqref{eq:unit}.
\end{proof}

\end{document}